\documentclass[10pt,twocolumn,letterpaper]{article}

\usepackage[pagenumbers]{preprintstyle}

\usepackage{microtype}

\usepackage{booktabs}
\usepackage{tabularx}
\usepackage{array}

\usepackage{colortbl}
\usepackage{booktabs,multirow}
\usepackage{amssymb}
\newcolumntype{Y}{>{\centering\arraybackslash}X}

\AtBeginDocument{\lefthyphenmin=2\righthyphenmin=3}

\definecolor{paperblue}{rgb}{0.21,0.49,0.74}
\usepackage[pagebackref,breaklinks,colorlinks,allcolors=paperblue]{hyperref}

\def\confName{Conference}
\def\confYear{}

\newcommand{\ReGICTitle}{ReGIC: Reciprocal Geometry Guidance with Image-Layer Coupling for Physically Stable Single-Image Amodal Scene Reconstruction}
\title{\ReGICTitle}
\providecommand{\thetitle}{\ReGICTitle}

\newif\ifReGICHTML
\makeatletter
\ifdefined\iflatexml
  \ReGICHTMLtrue
\else
  \ifdefined\lx@add@authors
    \ReGICHTMLtrue
  \fi
\fi
\makeatother

\ifReGICHTML
\author{%
  Jaehyeok Kim\\
  The Hong Kong University of Science and Technology (HKUST)\\
  jkimbf@connect.ust.hk
  \and
  Dan Xu\\
  The Hong Kong University of Science and Technology (HKUST)\\
  danxu@cse.ust.hk%
}
\else
\author{Jaehyeok Kim \hspace{7em} Dan Xu\thanks{Corresponding author}\\
The Hong Kong University of Science and Technology (HKUST)\\
\hspace{0.4em} {\tt\small jkimbf@connect.ust.hk} \hspace{3.4em} {\tt\small danxu@cse.ust.hk}\\
{\normalsize \enspace\href{https://stevejaehyeok.github.io/ReGIC_page}{\nolinkurl{stevejaehyeok.github.io/ReGIC_page}}}
}

\makeatletter
\apptocmd{\@maketitle}{\par\begingroup
    \centering
    \vspace{-0.5em}
    \includegraphics[width=0.95\textwidth]{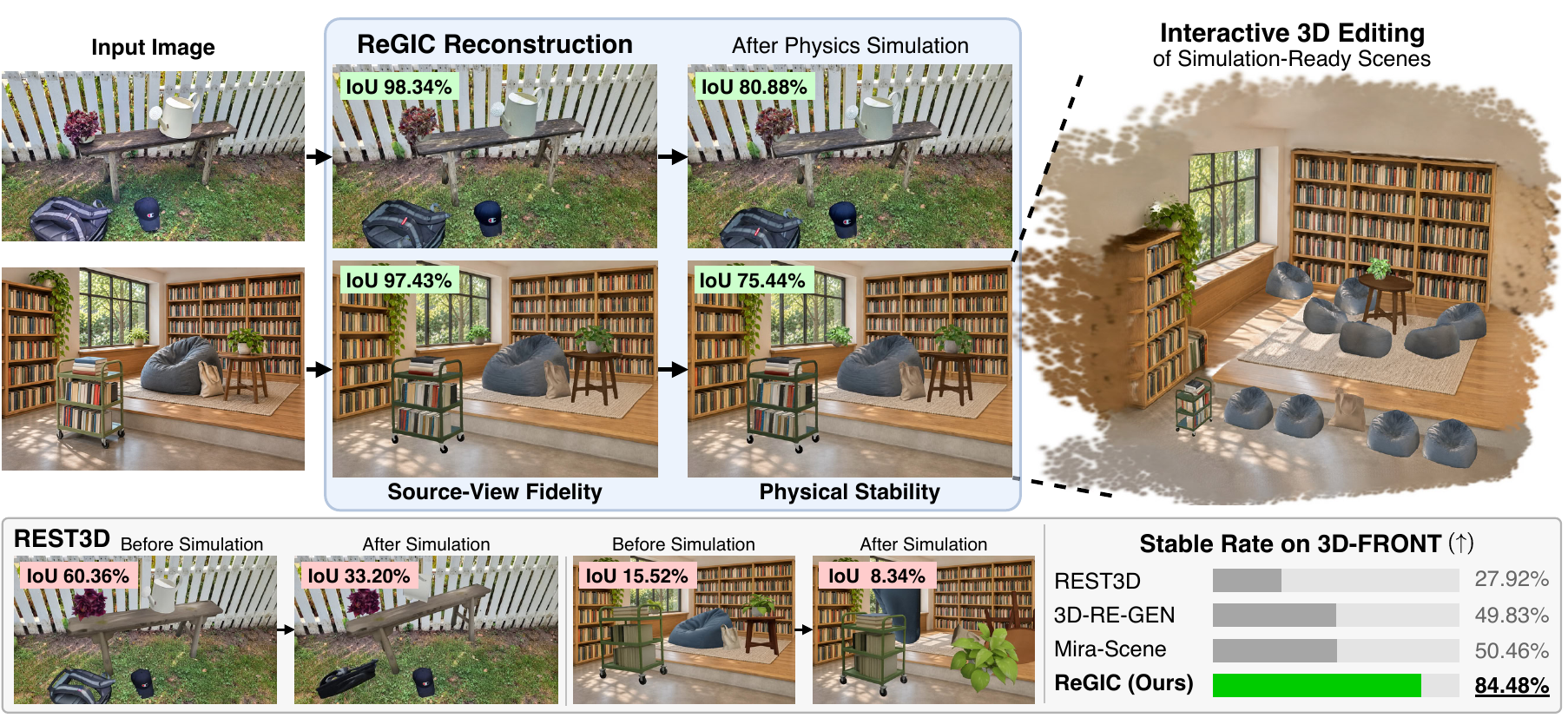}
    \captionsetup{hypcap=false}
    \vspace{-0.5em}
    \captionof{figure}{
        \textbf{Faithful and simulation-ready 3D scene reconstruction from a single image}. On a captured SPIn-NeRF image (top) and Library from our Custom Dataset (bottom), we show reconstructions before and after simulation for ReGIC and REST3D~\cite{ma2026rest3d}. ReGIC reconstructs the supporting geometry along with the objects, preserving their observed arrangement more closely. The right panels show object-level editing on Library and mean stability on 3D-FRONT.
    }
    \label{fig:teaser}
    \captionsetup{hypcap=true}
    \vspace{1.2em}
\par\endgroup}{}{}
\makeatother
\fi

\begin{document}
\maketitle
\begin{abstract}
Single-image amodal scene reconstruction requires complete object shapes that remain faithful to the observation and compatible with their surroundings. Independently generated shapes can exhibit geometric incompatibilities that pose and scale alignment alone cannot resolve, while monocular estimates can misrepresent the relative structure of partially occluded objects. We introduce ReGIC, a training-free framework that combines complementary priors from pretrained 3D object generation and monocular geometry estimation models. Reciprocal Geometry Guidance (RGG) uses object-relative depth to optimize the image features of a frozen scene refiner, and the refined geometry guides object regeneration in its scene context. Token Routing for Image-Layer Coupling (TRIC) reduces geometric disagreement across same-view images with different occlusion configurations. It routes corresponding tokens within a frozen encoder according to surface persistence, followed by one scalar alignment per image. Homography-based Rectification with adaptive framing aligns scene crops with the pixel-aligned generator's object-centered camera and accommodates observed geometry within its generation volume. On 80 3D-FRONT scenes, ReGIC improves geometric accuracy and achieves 97.31\% source-view IoU and 84.48\% stability. Across three AI-generated scenes and two captured SPIn-NeRF scenes, ReGIC also achieves the highest mean source-view IoU and physical stability among the seven methods evaluated on each set.
\end{abstract}

\ifReGICHTML
\begin{center}
  Corresponding author: Dan Xu \qquad
  \href{https://stevejaehyeok.github.io/ReGIC_page/}{Project page}
\end{center}
\par\begingroup
    \centering
    \vspace{-0.5em}
    \includegraphics[width=0.95\textwidth]{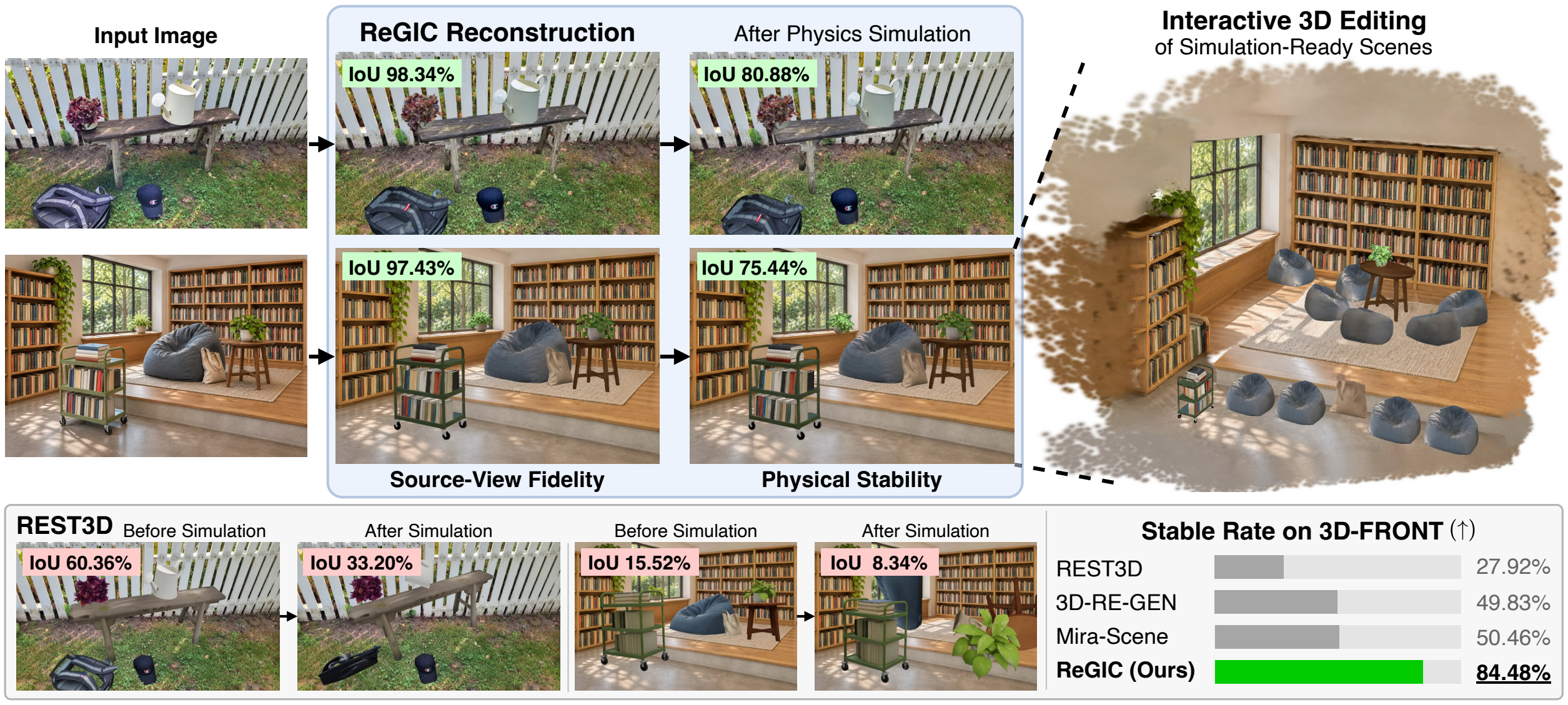}
    \captionsetup{hypcap=false}
    \vspace{-0.5em}
    \captionof{figure}{
        \textbf{Faithful and simulation-ready 3D scene reconstruction from a single image}. On a captured SPIn-NeRF image (top) and Library from our Custom Dataset (bottom), we show reconstructions before and after simulation for ReGIC and REST3D~\cite{ma2026rest3d}. ReGIC reconstructs the supporting geometry along with the objects, preserving their observed arrangement more closely. The right panels show object-level editing on Library and mean stability on 3D-FRONT.
    }
    \label{fig:teaser}
    \captionsetup{hypcap=true}
    \vspace{1.2em}
\par\endgroup
\fi
\section{Introduction}
\label{sec:intro}

Reconstructing an amodal 3D scene from a single image requires completing occluded objects and hidden scene surfaces while preserving observed appearance and spatial relationships.
For scene editing and physical interaction, completed objects must also fit their reconstructed surroundings.
A chair may look correct from the input view yet float above the floor or intersect it in 3D.
We target object-decomposed reconstructions with geometrically compatible object meshes and surrounding scene geometry.

Pretrained 3D object generation models~\cite{xiang2025trellis2,lai2025hunyuan3d25,sam3dteam2025sam3d,li2026pixal3d} and monocular geometry estimation models~\cite{bochkovskiy2025depthpro,wang2025moge2,kong2026moge3} provide complementary priors for this task.
The former synthesize complete object shapes, while the latter recover visible scene geometry and spatial layout.
A common compositional strategy generates objects independently and subsequently aligns them with the reconstructed scene~\cite{li2026pixal3d}.
However, when the relative geometry of object parts is incompatible with supporting surfaces, a single pose-and-scale transform cannot generally resolve the mismatch.
The scene geometry is also imperfect: we empirically observe inconsistent relative depths across visible parts of partially occluded objects.
Using these estimates as fixed constraints can propagate their errors into the generated shapes.
These limitations motivate refining both object shapes and scene geometry.

We introduce \textbf{ReGIC} (\textbf{Re}ciprocal Geometry \textbf{G}uidance with \textbf{I}mage-Layer \textbf{C}oupling), a training-free framework that combines these complementary priors through two core components: \textbf{RGG} (\textbf{R}eciprocal \textbf{G}eometry \textbf{G}uidance) and \textbf{TRIC} (\textbf{T}oken \textbf{R}outing for \textbf{I}mage-Layer \textbf{C}oupling).
TRIC improves geometric agreement across image layers, providing a common scene reference for RGG.
RGG uses generated object shapes to refine scene geometry, which in turn guides object regeneration.
We instantiate RGG with a pixel-aligned object generator~\cite{li2026pixal3d} that generates objects in the input camera frame.
Using its explicit image-to-geometry correspondences, we optimize the image features conditioning a frozen geometry refiner~\cite{kong2026moge3} to match the object priors' relative-depth structure while preserving previously reconstructed surroundings.
The refined point maps guide object regeneration under background-aware spatial constraints, allowing completed shapes to adapt to their surroundings.
All pretrained model parameters remain frozen.

Existing methods recover occluded scene context through 2D background inpainting to guide 3D reconstruction~\cite{mirzaei2023spinnerf,wang2024gscream,sautter20253dregen}.
Geometry estimated from the input and inpainted images must agree on common visible surfaces.
We refer to same-view images with different occlusion configurations as \textit{image layers}, which we construct through successive object removal and inpainting.
However, independent monocular inference can produce spatially varying discrepancies on shared surfaces that persist after global scale alignment.
TRIC addresses this issue by coupling monocular geometry encoding through mask-aware token routing within a frozen encoder.
Tokens are exchanged only between spatially corresponding patches unaffected by intervening object removals, reducing shared-surface disagreement before per-layer scalar alignment.

Reciprocal guidance also requires consistent image-to-geometry correspondence when adapting object generation to scene crops.
The pixel-aligned object generator~\cite{li2026pixal3d} back-projects image features into 3D using the generation camera parameters.
While cropping preserves the original viewing rays under adjusted intrinsics, interpreting an off-axis crop using the generator's centered camera configuration changes feature back-projection and can degrade generation quality.
Following the virtual-camera formulation of~\cite{yu2021pcls}, Homography-based Rectification (H-Rect) rectifies each crop to a target-oriented view using a homography consistent with the generation camera.
Adaptive framing expands the appearance crop when the observed object geometry does not fit in the generation volume.

We evaluate source-view fidelity, geometric accuracy, and configuration retention under simulation on 80 3D-FRONT scenes~\cite{fu20213dfront,huang2025midi}.
We further assess source-view agreement and simulated stability on three photorealistic scenes from our Custom Dataset and two captured scenes from SPIn-NeRF~\cite{mirzaei2023spinnerf}, including objects supported at different elevations.
Ablation studies examine the contributions of RGG, TRIC, and camera-consistent adaptation.

\begin{figure*}[!t]
  \centering
  \includegraphics[width=\textwidth]{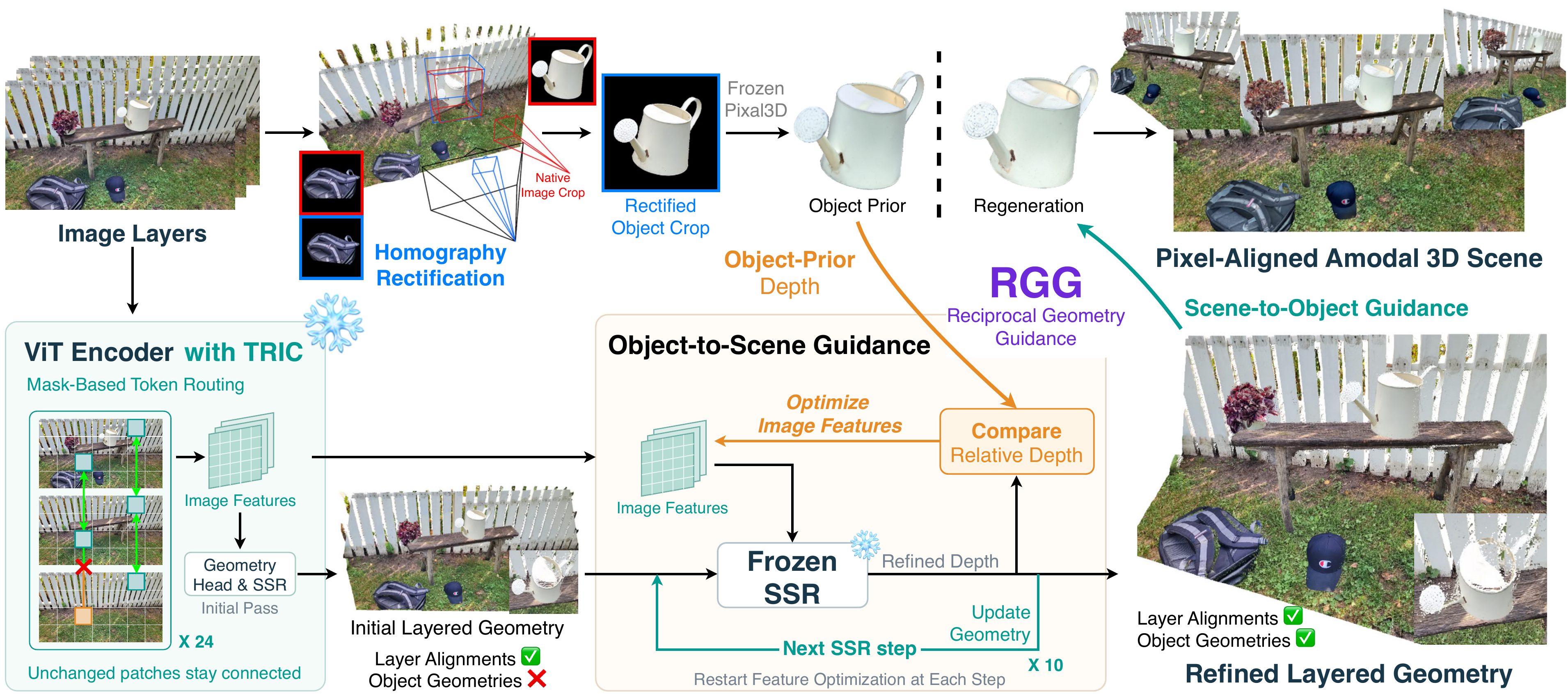}
  \caption{\textbf{ReGIC.} TRIC couples image layers to obtain consistent scene geometry, and H-Rect with adaptive framing supplies camera-consistent object priors. RGG transfers their relative-depth structure into a frozen scene refiner through image-feature optimization. The refined scene then provides geometric targets and surrounding context for object regeneration. All pretrained weights remain fixed.}
  \label{fig:framework}
\end{figure*}

Our contributions are threefold.

\begin{itemize}

\item We propose ReGIC, a training-free framework for amodal scene reconstruction in which complete object shape priors guide scene geometry refinement and the refined geometry in turn constrains object regeneration.

\item We introduce Token Routing for Image-Layer Coupling, a lightweight, training-free mechanism that couples monocular geometry encoding across layers by exchanging corresponding patch tokens only in unchanged regions, reducing shared-surface discrepancies before scalar alignment.

\item We develop a camera-consistent adaptation strategy for scene-conditioned object generation, combining H-Rect with adaptive framing to maintain image-to-geometry correspondence and accommodate the spatial extent of the guiding geometry.

\end{itemize}
\section{Related Work}
\label{sec:related_work}

\noindent\textbf{Single-Image Amodal Scene Reconstruction.}
Image-to-3D generators provide complete shape priors~\cite{xiang2025trellis,xiang2025trellis2}, and Amodal3R~\cite{wu2025amodal3r} and SAM~3D~\cite{sam3dteam2025sam3d} extend reconstruction to partially observed objects.
Scene reconstruction additionally requires compatible shapes and spatial relationships.
MIDI~\cite{huang2025midi}, I-Scene~\cite{ling2026iscene}, and CoPart~\cite{dong2025copart} model relationships among 3D components, while DepR~\cite{zhao2025depr} and 3D-Fixer~\cite{yin20263dfixer} incorporate estimated depth or partial geometry.
SceneComplete~\cite{agarwal2026scenecomplete} composes pretrained perception and generation models for scene completion from RGB-D observations.
Pixal3D~\cite{li2026pixal3d} places pixel-aligned objects by fitting scale and depth to a monocular point map, while Mira-Scene~\cite{sun2026mirascene} jointly generates geometry and canonical coordinate maps and recovers object similarity transforms through robust alignment to scene points.
For multi-view object reconstruction, ReconViaGen~\cite{chang2026reconviagen} integrates reconstruction priors into generation, while Mix3R~\cite{lin2026mix3r} jointly models generative shape priors and feed-forward geometry.
Geometric control of 3D generation has also been explored through learned conditioning~\cite{xia2026pointsto3d,dihlmann2026arbor,hu2026axolotl3d} and training-free guidance~\cite{fedele2026spacecontrol,delafuente2026spaceflow}.
RGG performs reciprocal object--scene refinement: generated object structure guides optimization of the scene refiner's image features, while the refined scene provides geometric targets for object regeneration.

\noindent\textbf{Physically Compatible Scene Reconstruction.}
CAST~\cite{yao2025cast}, REST3D~\cite{ma2026rest3d}, and 3D-RE-GEN~\cite{sautter20253dregen} use spatial relations and supporting surfaces to improve scene assembly.
PhysGen3D~\cite{chen2025physgen3d} reconstructs interactive scenes with physical properties, and SimuScene~\cite{lee2026simuscene} uses diagnostic simulation to revise amodal shapes.
PhyCAGE~\cite{yan2024phycage} optimizes Gaussian representations through physical simulation, while SPARCS~\cite{huang2026sparcs} jointly optimizes object shapes and poses under contact constraints given RGB-D observations.
$\phi$-Scene~\cite{li2026phi} infers support relations and uses rigid-body simulation to settle objects in that order.
Rather than directly optimizing a simulation-based objective, we address shape--scene disagreement during reciprocal reconstruction and use simulation to evaluate the resulting stability.

\noindent\textbf{Geometry across Completed Images.}
Inpainting-based methods~\cite{mirzaei2023spinnerf,wang2024gscream,sautter20253dregen,pan2025diga3d} recover scene context hidden by foreground objects.
The original and completed images must then yield compatible geometry on unchanged surfaces.
Monocular estimators~\cite{bochkovskiy2025depthpro,wang2025moge2,kong2026moge3} process individual images, while multi-view models~\cite{wang2024dust3r,wang2025vggt,keetha2026mapanything} jointly infer geometry across observations.
One4D~\cite{mione4d2026} further unifies appearance and geometry generation with reconstruction from images or video.
Feature propagation across corresponding regions has also been explored for temporally consistent video editing~\cite{geyer2024tokenflow}.
TRIC instead targets same-view image layers with different occlusion states.
It uses known removal masks to couple persistent surface features within a frozen monocular encoder, reducing discrepancies before scalar alignment.
\section{Method}
\label{sec:method}

\subsection{Overview}
\label{sec:overview}

Given a single RGB image $I_0$, we reconstruct a background surface $\mathcal B$ and amodal object meshes $\{\mathcal M_j\}_{j=1}^{N}$ in a shared camera frame.
Successive object removal and inpainting produce \emph{image layers} $\{I_i\}_{i=0}^{L}$ from the same viewpoint, ending in a clean-background image $I_L$.
Object $j$ has mask $M_j$ in layer $\ell(j)$, and $M_i^{\mathrm{rem}}$ marks removals from $I_i$ to $I_{i+1}$.

Our framework couples frozen MoGe-3~\cite{kong2026moge3} and Pixal3D~\cite{li2026pixal3d} models (Figure~\ref{fig:framework}).
TRIC couples image features $F_i$ across layers and produces point maps $P_i$ that we align to a common camera and scale (Section~\ref{sec:tric}).
H-Rect with adaptive framing supplies camera-consistent appearance crops for object generation (Section~\ref{sec:camera}).
RGG then uses generated object priors to refine scene geometry through image-feature optimization, and the refined geometry guides object regeneration (Section~\ref{sec:rgg}).

\begin{figure*}[!t]
  \centering
  \includegraphics[width=0.95\textwidth]{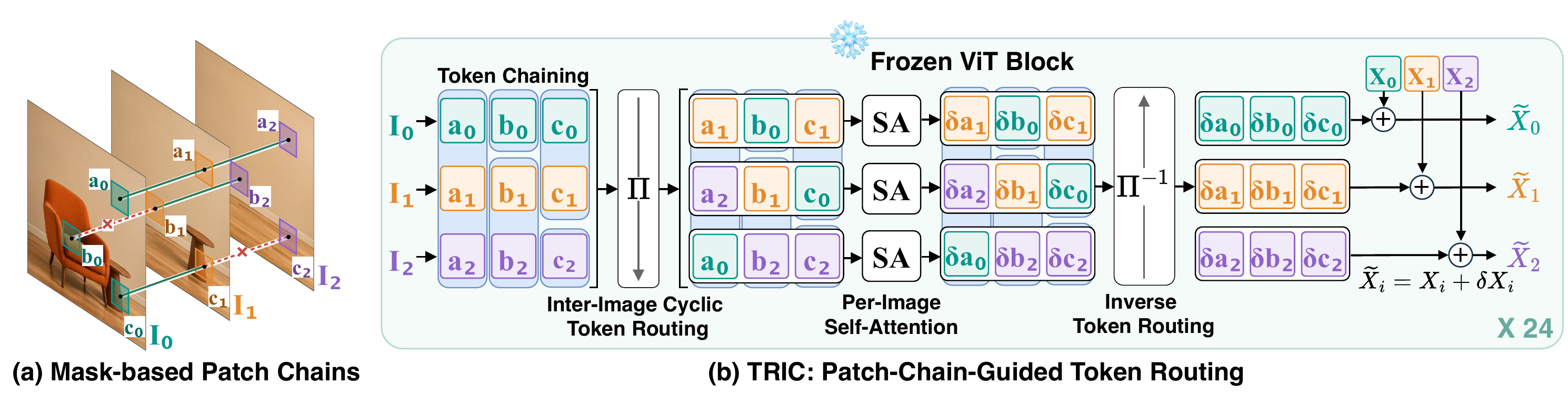}
  \vspace{-0.5em}
  \caption{\textbf{TRIC: Mask-Aware Cyclic Token Routing across Image Layers.}
  (a) Successive object removal produces a stack of image layers ($I_0,I_1,I_2$).
  Green connections indicate spatial patches with unchanged content, while red crosses mark removal boundaries that prevent token coupling.
  (b) Within each of the 24 frozen ViT encoder blocks, patch chains define cyclic permutations ($\Pi$) that exchange corresponding tokens across image-layer streams.
  Self-attention operates independently on the resulting mixed streams, and inverse routing ($\Pi^{-1}$) restores attention updates to their original positions before residual addition.
  The standard MLP residual is omitted for clarity.}
  \label{fig:tric}
\end{figure*}

\subsection{Reciprocal Geometry Guidance (RGG)}
\label{sec:rgg}

Object priors capture internal shape structure, while scene geometry provides placement and surrounding context. RGG exchanges these complementary constraints through a single reciprocal pass.
For each object, we first generate an appearance-conditioned mesh and render its camera-space depth $d_j$.
Scene geometry determines the generation frame but does not guide this initial sampling.
We refine scene layers from back to front and then regenerate the objects using the refined geometry.

\noindent\textbf{Object-to-Scene Refinement.}
Let $Q_i$ denote the refined point map of layer $i$, containing its objects and the inherited geometry of deeper layers.
Starting with $Q_L=P_L$, we initialize each layer as
\begin{equation}
 Q_i^{(0)}(p)=
 \begin{cases}
 P_i(p),&p\in S_i,\\
 Q_{i+1}(p),&p\notin S_i,
 \end{cases}
 \label{eq:compose}
\end{equation}
where $S_i$ is the union of valid correspondences between the layer's object masks and rendered prior depths.
Thus, pixels outside the current objects' valid support inherit the already-refined geometry $Q_{i+1}$.

Inspired by test-time feature refinement~\cite{wang2019pnpdepth,sofiiuk2020fbrs}, we optimize the image features conditioning MoGe-3's frozen Self-Guided Sparse 3D Refiner (SSR)~\cite{kong2026moge3}.
Let $\Phi_i$ be its learned image features derived from $F_i$.
We express their update as $r_i\odot\Delta$, where $r_i$ contains the channel-wise root-mean-square (RMS) magnitudes and $\Delta$ is the optimized perturbation relative to those magnitudes.
At refinement step $t$, the candidate point map is
\begin{equation}
 \widehat Q_i^{(t+1)}(\Delta)
 =\mathcal R_\theta\!\left(Q_i^{(t)},\Phi_i+r_i\odot\Delta\right).
 \label{eq:feature_proposal}
\end{equation}
The operator $\mathcal R_\theta$ includes SSR's depth update, upsampling of its low-resolution log-depth residual, and conversion to full-resolution camera-space depth.
We denote this depth by $\widehat D_\Delta$ and evaluate all geometric losses in this space.
The model weights, camera calibration, and positional feature channels remain fixed.

For object $j$, let $\Omega_j$ be its interior correspondence pixels.
We sample local and long-range pairs $(p,q)$ with $p,q\in\Omega_j$ and collect them in $E_j$.
Let $\mathcal J_i$ contain the objects in layer $i$ with sufficient prior correspondences. The relative-depth loss is
\begin{equation}
\mathcal L_{\mathrm{rel}} =
\sum_{j\in\mathcal J_i}
\frac{1}{|\mathcal J_i||E_j|}
\sum_{(p,q)\in E_j}
\rho_\beta\!\left(
\log\frac{\widehat D_\Delta(p)\,d_j(q)}
{\widehat D_\Delta(q)\,d_j(p)}
\right),
\label{eq:relative_depth}
\end{equation}
where $\rho_\beta$ is a smooth-$L_1$ penalty.
Pairs can span disconnected mask components belonging to the same object.
Log-depth differences cancel the prior's global scale, so this term needs no scale fit.

Relative depths constrain shape while leaving each object's overall depth unconstrained.
We therefore use $\mathcal L_{\mathrm{obj}}$ to anchor its mean log-depth to the initializer $Q_i^{(0)}$, and $\mathcal L_{\mathrm{ctx}}$ to penalize pixelwise log-depth changes in inherited context outside $S_i$.
Both retain the same reference throughout refinement.
We optimize
\begin{equation}
 \begin{aligned}
 \min_\Delta\quad&\mathcal L_{\mathrm{rel}}
 +\lambda_{\mathrm{obj}}\mathcal L_{\mathrm{obj}}
 +\lambda_{\mathrm{ctx}}\mathcal L_{\mathrm{ctx}}\\
 &+\lambda_f\operatorname{mean}(\Delta^2),
 \qquad\operatorname{RMS}(\Delta)\leq\epsilon_f.
 \end{aligned}
 \label{eq:feature_objective}
\end{equation}
Each step optimizes $\Delta$ with the current geometry held fixed, accepts a candidate geometry, and resets the feature perturbation for the next step.
After refinement, we align the supported object geometry to inherited context using a scale estimated on common ground pixels.
We retain this geometry inside $S_i$ and copy $Q_{i+1}$ outside $S_i$ to form $Q_i$.
This preserves the previously reconstructed context exactly.

\noindent\textbf{Scene-to-Object Generation.}
The refined point maps now provide scene-derived geometric targets for object regeneration.
We update each object's radial scale using its refined points and keep the resulting generation frame fixed.
The points in $M_j\cap S_{\ell(j)}$ are transformed into the generation cube and voxelized into a partial surface $O_j$.
Our scene-derived clean (unnoised) target $z_{\mathrm{obs}}=E(O_j)$, obtained with the frozen sparse-structure encoder $E$, carries the object geometry corrected by RGG into final generation.
Inspired by SpaceControl~\cite{fedele2026spacecontrol}, we initialize the sparse-structure latent at flow time $\tau$ as
\begin{equation}
 z_\tau=(1-\tau)z_{\mathrm{obs}}+\sigma_\tau\epsilon,
 \qquad\epsilon\sim\mathcal N(0,I),
 \label{eq:init}
\end{equation}
where $\sigma_\tau$ is the generator's native noise coefficient.
Inspired by the local geometric guidance of SpaceFlow~\cite{delafuente2026spaceflow}, we apply surface and exclusion guidance during sparse-structure sampling:
\begin{equation}
 \begin{aligned}
 \mathcal A_t(z)={}&z+\lambda_o(t)m_o\odot(z_{\mathrm{obs}}-z)\\
 &+\lambda_e(t)m_e\odot(z_{\emptyset}-z),
 \end{aligned}
 \label{eq:anchors}
\end{equation}
where $z_{\emptyset}=E(0)$, and $m_o$ and $m_e$ are disjoint surface and exclusion masks.
Here, $z$ is the sampling state immediately after a native flow step.
We apply $\mathcal A_t$ directly to this updated state, with both encoded targets remaining clean throughout sampling.
The exclusion mask conservatively marks cells wholly behind valid context from the clean background and earlier regenerated objects.
Objects are generated back to front, and guidance acts during sparse-structure sampling. In this return direction of RGG, the refined object geometry supplies positive evidence and its reconstructed surroundings supply exclusion constraints.

For final assembly, pixel-aligned generation permits a camera-radial scale correction to improve object--background clearance while preserving each vertex's image projection.
We combine the corrected meshes with $\mathcal B$.

\subsection{Token Routing for Image-Layer Coupling}
\label{sec:tric}

Independent monocular inference can assign spatially inconsistent geometry to surfaces shared across image layers.
TRIC couples encoder features at corresponding patches unaffected by removal and inpainting.

\noindent\textbf{Patchwise Persistence.}
We project each dilated removal mask onto the encoder grid and set $B_i(p)=1$ when patch $p$ intersects the affected region.
Layers $i$ and $j>i$ share unchanged content at $p$ when
\begin{equation}
 C_{ij}(p)=\prod_{k=i}^{j-1}\bigl(1-B_k(p)\bigr)=1.
 \label{eq:common}
\end{equation}
This relation partitions layers into contiguous persistence groups at each patch.
For example, a patch changed between $I_0$ and $I_1$ but unchanged between $I_1$ and $I_2$ couples the latter two layers without coupling either to $I_0$.
Thus, newly revealed surfaces can share features across later layers without mixing tokens across removal boundaries.

\begin{table*}[t]
\centering
\caption{\textbf{Quantitative Comparison on 3D-FRONT with GT-ICP-Aligned Geometry.}
We report means over 80 scenes (78 for native-input 3D-RE-GEN). The two blocks use native and shared-layer inputs, respectively. $\dagger$ marks scene adaptations and $\ddagger$ guided DepR. GT-ICP applies only to CD, F@5cm, and B-IoU. CD and Drift are in cm. All other metrics, including the collision rate (Coll.), are reported as percentages. \textbf{Bold} and \underline{underlined} values rank first and second within each block.}
\label{tab:front80_main}
\setlength{\tabcolsep}{6.5pt}
% \fontsize{8.3pt}{9.95pt}\selectfont
% \renewcommand{\arraystretch}{1.05}
\footnotesize
\begin{tabularx}{\textwidth}{@{}c>{\raggedright\arraybackslash}X*{11}{c}}
\toprule
& & \multicolumn{4}{c}{Geometry}
& \multicolumn{3}{c}{Physics}
& \multicolumn{4}{c}{Post-simulation Geometry} \\
\cmidrule(lr){3-6}\cmidrule(lr){7-9}\cmidrule(l){10-13}
& Method & IoU $\uparrow$ & CD $\downarrow$ & F@5cm $\uparrow$ & B-IoU $\uparrow$
& Coll. $\downarrow$ & Stable $\uparrow$ & Drift $\downarrow$
& IoU $\uparrow$ & CD $\downarrow$ & F@5cm $\uparrow$ & B-IoU $\uparrow$ \\
\midrule
\noalign{\vskip-\belowrulesep}
\multirow{10}{*}[-\cmidrulewidth]{\rotatebox[origin=c]{90}{\textbf{Native Baseline Inputs}}}
& MIDI~\cite{huang2025midi} & 69.00 & 5.92 & 67.32 & \underline{73.14} & 6.46 & 35.67 & 27.41 & 53.19 & 22.61 & 37.95 & \underline{55.08} \\
& DepR$^\ddagger$~\cite{zhao2025depr} & 64.60 & 9.37 & 44.90 & 58.33 & 7.42 & 21.56 & 30.07 & 47.43 & 26.99 & 24.14 & 43.14 \\
& SAM~3D$^\dagger$~\cite{sam3dteam2025sam3d} & 53.82 & 7.50 & 59.18 & 62.97 & 21.63 & 23.38 & 45.49 & 39.92 & 42.06 & 28.05 & 39.92 \\
& I-Scene~\cite{ling2026iscene} & 74.96 & \underline{5.77} & \underline{73.17} & 72.43 & 17.81 & 26.50 & 36.52 & 50.62 & 34.09 & 32.19 & 46.36 \\
& 3D-Fixer~\cite{yin20263dfixer} & 79.63 & 6.31 & 63.86 & 68.96 & 5.71 & 35.94 & 28.96 & 57.37 & 25.34 & 32.83 & 51.69 \\
& REST3D~\cite{ma2026rest3d} & 52.60 & 8.57 & 60.60 & 65.36 & \underline{0.83} & 27.92 & 32.72 & 41.42 & 28.44 & 30.51 & 44.72 \\
& Pixal3D$^\dagger$~\cite{li2026pixal3d} & \underline{88.56} & 6.97 & 61.22 & 65.03 & 5.00 & \underline{55.60} & \underline{15.62} & \underline{67.73} & \underline{17.03} & \underline{41.83} & 54.95 \\
\noalign{\vskip-\aboverulesep}
\cmidrule(l){2-13}
\noalign{\vskip-\belowrulesep}
& 3D-RE-GEN~\cite{sautter20253dregen} & 71.54 & 8.74 & 54.77 & 63.65 & 13.14 & 49.83 & 33.10 & 52.75 & 33.80 & 31.18 & 46.42 \\
& Mira-Scene~\cite{sun2026mirascene} & 71.12 & 9.01 & 60.89 & 66.22 & 25.65 & 50.46 & 19.84 & 59.27 & 19.96 & 39.29 & 52.06 \\
\noalign{\vskip-\aboverulesep}
\cmidrule(l){2-13}
\noalign{\vskip-\belowrulesep}
& \textbf{Ours} & \textbf{97.31} & \textbf{4.57} & \textbf{74.38} & \textbf{76.41} & \textbf{0.63} & \textbf{84.48} & \textbf{3.64} & \textbf{84.98} & \textbf{5.73} & \textbf{67.15} & \textbf{73.15} \\
\noalign{\vskip-\aboverulesep}
\midrule
\midrule
\noalign{\vskip-\belowrulesep}
\multirow{10}{*}[-\cmidrulewidth]{\rotatebox[origin=c]{90}{\textbf{Shared Layer Inputs}}}
& MIDI~\cite{huang2025midi} & 69.64 & 8.34 & 63.32 & 69.77 & 9.77 & 34.50 & 28.36 & 53.15 & 26.01 & 35.58 & 52.95 \\
& DepR$^\ddagger$~\cite{zhao2025depr} & 64.63 & 9.66 & 43.65 & 57.74 & 10.58 & 17.81 & 37.97 & 47.14 & 36.33 & 23.77 & 41.49 \\
& SAM~3D$^\dagger$~\cite{sam3dteam2025sam3d} & 53.97 & 6.10 & 63.47 & 67.12 & 16.63 & 26.71 & 31.27 & 40.01 & 24.67 & 30.93 & 43.49 \\
& I-Scene~\cite{ling2026iscene} & 70.89 & 8.20 & 66.24 & 70.01 & 10.08 & 27.58 & 33.63 & 50.65 & 29.31 & 31.27 & 46.76 \\
& 3D-Fixer~\cite{yin20263dfixer} & 80.97 & 6.30 & 65.40 & 72.32 & 4.79 & 39.56 & 29.31 & 55.96 & 26.89 & 33.09 & 53.41 \\
& REST3D~\cite{ma2026rest3d} & 52.96 & 6.38 & 65.48 & 69.72 & \textbf{0.00} & 25.67 & 32.96 & 41.42 & 27.05 & 32.32 & 45.26 \\
& Pixal3D$^\dagger$~\cite{li2026pixal3d} & \underline{88.56} & 6.97 & 61.22 & 65.03 & 5.00 & 55.60 & \underline{15.62} & \underline{67.73} & \underline{17.03} & 41.83 & 54.95 \\
\noalign{\vskip-\aboverulesep}
\cmidrule(l){2-13}
\noalign{\vskip-\belowrulesep}
& 3D-RE-GEN~\cite{sautter20253dregen} & 72.59 & 10.58 & 57.99 & 66.12 & 9.79 & 46.56 & 35.29 & 52.28 & 30.89 & 31.45 & 47.17 \\
& Mira-Scene~\cite{sun2026mirascene} & 76.83 & \underline{5.32} & \underline{67.64} & \underline{74.78} & 7.67 & \underline{59.69} & 18.57 & 64.33 & 17.69 & \underline{43.63} & \underline{58.36} \\
\noalign{\vskip-\aboverulesep}
\cmidrule(l){2-13}
\noalign{\vskip-\belowrulesep}
& \textbf{Ours} & \textbf{97.31} & \textbf{4.57} & \textbf{74.38} & \textbf{76.41} & \underline{0.63} & \textbf{84.48} & \textbf{3.64} & \textbf{84.98} & \textbf{5.73} & \textbf{67.15} & \textbf{73.15} \\
\noalign{\vskip-\aboverulesep}
\bottomrule
\end{tabularx}
\end{table*}

\noindent\textbf{Cyclic Token Routing.}
At every encoder block $b$, we independently sample a uniform cyclic shift from $\{0,\ldots,g-1\}$ for each patch and persistence group of size $g$.
The resulting bijection $\Pi_b$ includes identity shifts and operates on all eligible patches.
Singleton groups and prefix tokens remain in their original streams.
Let $X_b=[X_{b,0},\ldots,X_{b,L}]$ be the layer-wise token sequences entering block $b$.
We apply the frozen self-attention $\mathcal A_b$ to the routed, layer-normalized tokens and inverse-route its update, $\delta X_b=\Pi_b^{-1}\mathcal A_b(\Pi_b\operatorname{LN}(X_b))$.
The original residual stream of each image layer is then updated as
\begin{equation}
 \widetilde{X}_{b,i}=X_{b,i}+\delta X_{b,i},
 \label{eq:tric}
\end{equation}
where $\mathcal A_b$ includes the pretrained attention layer scaling, and $\delta X_{b,i}$ is the inverse-routed update for layer $i$.
The pretrained MLP residual then operates in each original stream.
This preserves each layer's original residual stream while restricting direct cross-layer token routing to persistent patches.
We apply cyclic token routing across all 24 encoder blocks without increasing the attention sequence length.
The resulting features $F_i$ also condition SSR.
We express decoded points on shared camera rays and resolve the remaining scale ambiguity with one scalar per layer, using the clean-background prediction as the alignment reference.

\subsection{Virtual Camera Adaptation}
\label{sec:camera}

\noindent\textbf{Homography-based Rectification (H-Rect).}
Pixel-aligned generation back-projects appearance features through its conditioning camera~\cite{li2026pixal3d}.
To match the generator's object-centered camera configuration, we express off-axis scene crops in a corresponding virtual view.
Following the virtual-camera construction of~\cite{yu2021pcls}, H-Rect rotates the viewing direction toward the object while retaining the optical center.
Let $K$ be the shared scene intrinsics, $K_j$ the centered virtual intrinsics, and $R_j$ the rotation from virtual to scene coordinates.
The image warp is
\begin{equation}
 \bar p_j\sim H_j\bar p,
 \qquad H_j=K_jR_j^\top K^{-1}.
 \label{eq:homography}
\end{equation}
We warp the masked appearance with $H_j$ and supply the matching virtual camera to Pixal3D.
We map the generated mesh back to scene coordinates using $R_j$ and a camera-radial scale.
This keeps appearance, viewing rays, and generated geometry in correspondence.

\noindent\textbf{Adaptive Framing.}
The appearance crop alone may leave insufficient room for the observed 3D extent inside the generator's bounded cube.
We orient the virtual camera toward the projected bounding-box center of the object's valid points and start from its full appearance mask.
We then enlarge the crop and adjust the virtual intrinsics together to find a feasible radial placement of the retained points inside the generation cube.
We can further enlarge the crop if the object's expected amodal extent exceeds its observed extent.
The initial prior and final generation share the rectified appearance, with radial scale updated after scene refinement.

\section{Experiments}
\label{sec:exp}

\subsection{Experimental Setup}
\label{sec:exp_setup}

\noindent\textbf{Datasets and Baselines.}
We evaluate 80 MIDI-preprocessed 3D-FRONT test scenes~\cite{fu20213dfront,huang2025midi} with ground-truth geometry, three photorealistic images generated with OpenAI's
ChatGPT~\cite{openai2026chatgptimages} for our Custom Dataset (Library, Mountain, and Street), and one RGB image from each of two SPIn-NeRF scenes (\#10 and \#12)~\cite{mirzaei2023spinnerf}.
All three comparisons include SAM~3D~\cite{sam3dteam2025sam3d}, Pixal3D~\cite{li2026pixal3d}, I-Scene~\cite{ling2026iscene}, REST3D~\cite{ma2026rest3d}, 3D-RE-GEN~\cite{sautter20253dregen}, and Mira-Scene~\cite{sun2026mirascene}. On 3D-FRONT, we also evaluate MIDI~\cite{huang2025midi}, DepR~\cite{zhao2025depr}, and 3D-Fixer~\cite{yin20263dfixer}.

\noindent\textbf{Input Settings.}
On 3D-FRONT, we compare native baseline inputs with shared image layers constructed by successive object removal and inpainting. ReGIC and adapted Pixal3D use the same layers in both settings.

\noindent\textbf{Metrics.}
On 3D-FRONT, we evaluate source-view mask IoU, Chamfer distance (CD), F-score at 5\,cm (F@5cm), and bounding-box IoU (B-IoU) before and after simulation. Only the three 3D geometry metrics use GT-ICP.
Physical metrics include initial inter-object collision, stability, and drift. On the Custom Dataset and SPIn-NeRF, we report scene-wise means for source IoU and simulation metrics, with drift in predicted scene units.

\noindent\textbf{Implementation.}
We freeze all pretrained parameters. We use cyclic TRIC and one RGG pass with ten SSR updates per image layer with valid object correspondences.
Final sparse-structure sampling starts at $\tau=0.91$.
ReGIC uses background-estimated FoV enabled by TRIC.
ReGIC and adapted Pixal3D apply 1\,mm background clearance via projection-preserving radial scaling.

\begin{figure*}[!t]
  \centering
  \includegraphics[width=\textwidth]{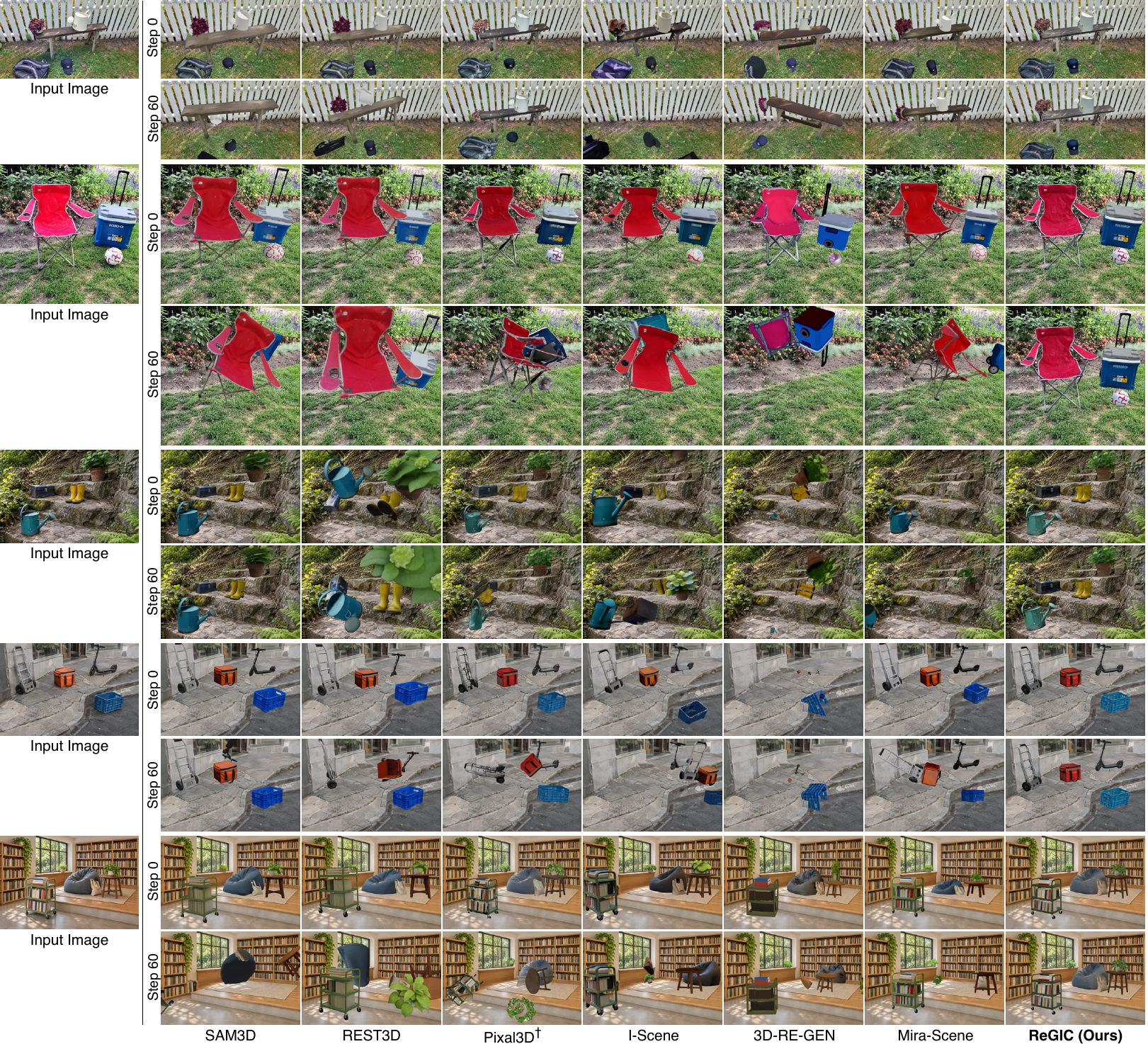}
  \caption{\textbf{Source-view reconstruction and physical simulation on SPIn-NeRF and the Custom Dataset.}
  The five groups show, from top to bottom, SPIn-NeRF~\#10 (bench) and \#12 (camping chair), then Mountain, Street, and Library from our Custom Dataset.
  The left column shows the input. For each method, the two rows show the same view at initialization (Step~0) and after one second of simulation (Step~60).}
  \label{fig:custom_qualitative}
\end{figure*}

\subsection{Comparisons}
\label{sec:exp_comparisons}

\noindent\textbf{Reconstruction Accuracy.}
ReGIC leads all four reconstruction metrics in both input settings (Table~\ref{tab:front80_main}). With native inputs, adapted Pixal3D gives the closest baseline silhouettes, while I-Scene achieves the best baseline F@5cm.
ReGIC uses the same frozen object generator and completed layers as adapted Pixal3D, yet improves source-view IoU from 88.56\% to 97.31\% and F@5cm from 61.22\% to 74.38\%. F@5cm uses a single scene-wide alignment, so an object at the wrong relative depth can match its silhouette and still score poorly in 3D. ReGIC improves both criteria with the image evidence held fixed.
The ablations distinguish the two contributions. TRIC reduces disagreement on surfaces shared across layers (Table~\ref{tab:tric_ablation}). With TRIC held fixed, incorporating object priors into scene refinement further improves F@5cm over one-way guidance (Table~\ref{tab:rgg_tric_ablation}).

\begin{table}[t]
\centering
\caption{\textbf{Ablation of TRIC and RGG on 3D-FRONT.}
Results over 80 scenes.
``RGG only'' removes TRIC; ``One-way + TRIC'' uses one-way scene guidance with TRIC.
CD and both F@5cm columns use GT-ICP; the last column is evaluated after simulation.
CD is in cm and other metrics are percentages.
Best and second-best values are \textbf{bold} and \underline{underlined}.}
\label{tab:rgg_tric_ablation}
\footnotesize
\setlength{\tabcolsep}{2pt}
\begin{tabular*}{\linewidth}{@{\extracolsep{\fill}}l*{5}{c}@{}}
\toprule
& \multicolumn{2}{c}{Geometry}
& \multicolumn{2}{c}{Physics}
& Post-sim. \\
\cmidrule(lr){2-3}\cmidrule(lr){4-5}\cmidrule(l){6-6}
Method & CD $\downarrow$ & F@5cm $\uparrow$
& Collision $\downarrow$ & Stable $\uparrow$ & F@5cm $\uparrow$ \\
\midrule
Independent & 5.26 & 70.47 & 2.71 & 82.94 & 63.19 \\
TRIC only & 4.91 & 72.41 & 3.96 & 82.60 & 64.90 \\
RGG only & 4.96 & 71.81 & \underline{2.29} & 82.25 & 64.24 \\
One-way + TRIC & \underline{4.68} & \underline{73.54} & 2.71 & \underline{83.54} & \underline{65.45} \\
\midrule
\textbf{Full Model} & \textbf{4.57} & \textbf{74.38} & \textbf{0.63} & \textbf{84.48} & \textbf{67.15} \\
\bottomrule
\end{tabular*}
\end{table}

\begin{table}[t]
\centering
\caption{\textbf{Effect of TRIC on Cross-Layer Consistency.}
Results on full image-layer stacks from 80 3D-FRONT scenes.
$\Delta\mathrm{FoV}$ measures native layer--background camera disagreement in degrees;
the remaining errors are in units of $10^{-2}$.
Lower is better.
Best and second-best values are \textbf{bold} and \underline{underlined}.}
\label{tab:tric_ablation}
\footnotesize
\setlength{\tabcolsep}{2.4pt}
\begin{tabular*}{\linewidth}{@{\extracolsep{\fill}}l*{4}{c}@{}}
\toprule
& $\Delta\mathrm{FoV}$ & Shared surface & Hidden BG & Layers \\
\cmidrule(lr){2-2}\cmidrule(lr){3-3}\cmidrule(lr){4-4}\cmidrule(l){5-5}
Method & $(^\circ)\downarrow$ & Rel.\ error $\downarrow$
& AbsRel $\downarrow$ & AbsRel $\downarrow$ \\
\midrule
Independent & \underline{2.585} & \underline{1.32} & \textbf{1.83} & \underline{1.98} \\
\midrule
\textbf{TRIC (Ours)} & \textbf{0.250} & \textbf{0.25} & \underline{1.92} & \textbf{1.94} \\
\bottomrule
\end{tabular*}
\end{table}

\noindent\textbf{Physical Stability.}
I-Scene, the strongest native-input baseline by initial F@5cm, trails ReGIC by only 1.2 percentage points. After one second under gravity, the gap grows to 35.0 points. Each method retains its initial GT-ICP transform for scoring, so object motion affects the endpoint comparison. Mean drift is 36.52\,cm for I-Scene and 3.64\,cm for ReGIC.
Shared-input REST3D starts with zero inter-object collision, yet its mean stability is 25.67\%, compared with 84.48\% for ReGIC. Together, these comparisons show that ReGIC better preserves object poses under gravity even when a baseline closely matches its initial surface accuracy or avoids all initial inter-object overlap. The geometric advantage also persists without output-specific GT-ICP (Table~\ref{tab:front80_native_supp}).

\noindent\textbf{Reconstruction and Stability on Realistic Inputs.}
The five scenes in Figure~\ref{fig:custom_qualitative} test different forms of support. On Mountain, ReGIC keeps three of four targets stable on steps at different elevations, versus none for REST3D or Mira-Scene. In Library, four of six remain stable with ReGIC, while adapted Pixal3D's cart tips. On Street, the hand truck leans against the wall and the crate rests below the curb. Every method starts free of inter-object collisions, yet all four targets remain stable with ReGIC and at most one with any baseline. The initial collision test misses both lateral support from the wall and support at different heights.
On captured SPIn-NeRF~\#10, I-Scene's bench overturns during simulation. On \#12, only ReGIC keeps all three targets stable. Across the two scenes, ReGIC and adapted Pixal3D recover all eight visible targets with zero initial inter-object collision, yet their mean stability scores are 80\% and 10\%, respectively (Table~\ref{tab:supp_realistic_physics}). Even with all targets present and the background held fixed, ReGIC's objects retain their observed poses more often under gravity.

\subsection{Ablation Studies}
\label{sec:exp_ablation}

\noindent\textbf{RGG and TRIC.}
Table~\ref{tab:rgg_tric_ablation} examines the contributions of TRIC, object-to-scene and scene-to-object guidance.
Exclusion guidance is retained in all five configurations.
One-way + TRIC uses unrefined TRIC point maps for object generation; the full model first refines these maps using appearance-conditioned object priors.
Detailed configuration and camera policies are given in Section~\ref{sec:supp_configuration}.
TRIC and RGG individually improve geometric accuracy, although neither consistently improves physical stability.
The full model leads all five metrics in Table~\ref{tab:rgg_tric_ablation}, reducing CD from 5.26 to 4.57\,cm and increasing F@5cm from 70.47\% to 74.38\% over independent inference.
Compared with one-way guidance, the full model raises post-simulation F@5cm from 65.45\% to 67.15\%. Reciprocal guidance reduces mean collision from 2.71\% to 0.63\%.
Figure~\ref{fig:supp_rgg_effects} illustrates how reciprocal guidance affects object shape and reduces floor penetration before the final clearance correction.

\begin{table}[t]
\centering
\caption{\textbf{Ablation of Camera Adaptation.}
Results for Pixal3D on 80 3D-FRONT scenes.
Rect. and Frame denote homography rectification and adaptive framing.
With neither enabled, we use source-derived crop-$K$.
IoU is measured in the source view; CD, F@5cm, and B-IoU use GT-ICP.
CD is in cm and other metrics are percentages.
Best and second-best values are \textbf{bold} and \underline{underlined}.}
\label{tab:camera_ablation}
\footnotesize
\setlength{\tabcolsep}{2.4pt}
\begin{tabular*}{\linewidth}{@{\extracolsep{\fill}}*{6}{c}@{}}
\toprule
\multicolumn{2}{c}{Adaptation}
& Source view & \multicolumn{3}{c}{Geometry} \\
\cmidrule(lr){1-2}\cmidrule(lr){3-3}\cmidrule(l){4-6}
Rect. & Frame & IoU $\uparrow$ & CD $\downarrow$ & F@5cm $\uparrow$ & B-IoU $\uparrow$ \\
\midrule
\textendash & \textendash & 88.57 & 6.77 & 63.66 & 65.40 \\
$\checkmark$ & \textendash & \underline{95.70} & \underline{6.50} & \underline{69.63} & \underline{67.97} \\
\textendash & $\checkmark$ & 88.40 & 7.13 & 64.67 & 65.23 \\
\midrule
$\checkmark$ & $\checkmark$ & \textbf{95.73} & \textbf{5.76} & \textbf{70.28} & \textbf{69.78} \\
\bottomrule
\end{tabular*}
\end{table}

\noindent\textbf{Cross-Layer Consistency.}
Table~\ref{tab:tric_ablation} evaluates full image-layer stacks before RGG.
Native camera disagreement is the maximum absolute horizontal or vertical FoV difference between each non-background layer and the clean background, averaged over layers and scenes.
Geometry comparisons use common camera rays and identical scale alignment.
TRIC reduces FoV disagreement from $2.585^\circ$ to $0.250^\circ$ and shared-surface error from $0.0132$ to $0.0025$, corresponding to reductions of approximately 90\% and 81\%.
Average layer depth error changes little, while hidden-background error increases slightly.
The main benefit of TRIC is therefore improved agreement on shared surfaces.

\noindent\textbf{Camera Adaptation.}
Table~\ref{tab:camera_ablation} isolates H-Rect and adaptive framing in Pixal3D.
Rectification improves source IoU from 88.57\% to 95.70\%, supporting more consistent image-to-geometry correspondence.
Adding adaptive framing further reduces CD from 6.50 to 5.76\,cm while retaining 95.73\% source IoU.
Framing alone does not consistently improve accuracy, whereas the combined adaptation performs best across all reported metrics.
These results indicate that accommodating the guiding geometry is most effective when the appearance and generation cameras are also consistent.
Figure~\ref{fig:homography_rectification_qualitative} shows mask overlays and the corresponding changes in object shape. This ablation uses a separate configuration from the adapted Pixal3D baseline in Table~\ref{tab:front80_main}.

\section{Conclusion}
\label{sec:conclusion}

We presented ReGIC, a training-free framework that combines frozen object-generation and monocular geometry priors for single-image amodal scene reconstruction.
RGG transfers generated relative-depth structure into scene refinement and uses refined geometry to guide object regeneration.
TRIC improves cross-layer consistency, while H-Rect and adaptive framing maintain camera-consistent generation.
Experiments on 3D-FRONT show improved source-view fidelity, geometric accuracy, and stability, with better configuration retention after simulation.
Across three photorealistic scenes from our Custom Dataset and two captured SPIn-NeRF scenes, ReGIC also improves mean source-view agreement and stability over the six baselines evaluated.
The framework remains sensitive to errors in object masks, inpainted layers, and pretrained geometry priors.

{
    \small
    \bibliographystyle{ieeenat_fullname}
    \bibliography{main}

@String(CVPR= {IEEE Conf. Comput. Vis. Pattern Recog.})

@String(ICCV= {Int. Conf. Comput. Vis.})

@String(ECCV= {Eur. Conf. Comput. Vis.})

@String(TOG= {ACM Trans. Graph.})

@String(ICLR = {Int. Conf. Learn. Represent.})

@String(CVPR  = {CVPR})

@String(ICCV  = {ICCV})

@String(ECCV  = {ECCV})

@String(TOG   = {ACM TOG})

@String(ICLR  = {ICLR})

@inproceedings{bochkovskiy2025depthpro,
  title         = {{Depth Pro: Sharp Monocular Metric Depth in Less Than a Second}},
  author        = {Aleksei Bochkovskii and Ama\"{e}l Delaunoy and Hugo Germain and Marcel Santos and Yichao Zhou and
                  Stephan R. Richter and Vladlen Koltun},
  booktitle     = {ICLR},
  year          = {2025},
}

@inproceedings{wang2025moge2,
  title         = {{MoGe-2: Accurate Monocular Geometry with Metric Scale and Sharp Details}},
  author        = {Ruicheng Wang and Sicheng Xu and Yue Dong and Yu Deng and Jianfeng Xiang and Zelong Lv and
                  Guangzhong Sun and Xin Tong and Jiaolong Yang},
  booktitle     = {NeurIPS},
  year          = {2025},
}

@inproceedings{kong2026moge3,
  title         = {{MoGe-3: Fine-Detail Monocular Geometry Estimation with Self-Guided Sparse Volumetric Refinement}},
  author        = {Lingyu Kong and Ruicheng Li and Ruicheng Wang and Sicheng Xu and Chengtang Yao and Jianfeng Xiang and
                  Jiaolong Yang},
  booktitle     = {NeurIPS},
  year          = {2026},
}

@inproceedings{wang2025vggt,
  title         = {{VGGT: Visual Geometry Grounded Transformer}},
  author        = {Wang, Jianyuan and Chen, Minghao and Karaev, Nikita and Vedaldi, Andrea and Rupprecht, Christian and
                  Novotny, David},
  booktitle     = {CVPR},
  year          = {2025},
}

@inproceedings{keetha2026mapanything,
  title         = {{{MapAnything}: Universal Feed-Forward Metric {3D} Reconstruction}},
  author        = {Nikhil Keetha and Norman M\"uller and Johannes Sch\"onberger and Lorenzo Porzi and Yuchen Zhang and
                  Tobias Fischer and Arno Knapitsch and Duncan Zauss and Ethan Weber and Nelson Antunes and
                  Jonathon Luiten and Manuel Lopez-Antequera and Samuel Rota Bul\`o and Christian Richardt and
                  Deva Ramanan and Sebastian Scherer and Peter Kontschieder},
  booktitle     = {3DV},
  year          = {2026},
}

@inproceedings{xiang2025trellis2,
  title         = {{Native and Compact Structured Latents for 3D Generation}},
  author        = {Xiang, Jianfeng and Chen, Xiaoxue and Xu, Sicheng and Wang, Ruicheng and Lv, Zelong and Deng, Yu and
                  Zhu, Hongyuan and Dong, Yue and Zhao, Hao and Yuan, Nicholas Jing and Yang, Jiaolong},
  booktitle     = {CVPR},
  year          = {2026},
}

@article{lai2025hunyuan3d25,
  title         = {{Hunyuan3D 2.5: Towards High-Fidelity 3D Assets Generation with Ultimate Details}},
  author        = {Tencent Hunyuan3D Team},
  journal       = {arXiv preprint arXiv:2506.16504},
  year          = {2025},
}

@inproceedings{sam3dteam2025sam3d,
  title         = {{{SAM 3D}: 3Dfy Anything in Images}},
  author        = {Chen, Xingyu and CHU, FU-JEN and Gleize, Pierre and Liang, Kevin J and Sax, Alexander and Tang, Hao and
                  Wang, Weiyao and Guo, Michelle and Hardin, Thibaut and Li, Xiang and Lin, Aohan and Liu, Jia-Wei and
                  Ma, Ziqi and Sagar, Anushka and Song, Bowen and Wang, Xiaodong and Yang, Jianing and Zhang, Bowen and
                  Doll\'ar, Piotr and Gkioxari, Georgia and Feiszli, Matt and Malik, Jitendra},
  booktitle     = {CVPR},
  year          = {2026},
}

@inproceedings{li2026pixal3d,
  title         = {{{Pixal3D}: Pixel-Aligned 3D Generation from Images}},
  author        = {Li, Dong-Yang and Zhao, Wang and Chen, Yuxin and Hu, Wenbo and Guo, Meng-Hao and Zhang, Fang-Lue and
                  Shan, Ying and Hu, Shi-Min},
  booktitle     = {SIGGRAPH},
  year          = {2026},
}

@inproceedings{yu2021pcls,
  title         = {{{PCLs}: Geometry-Aware Neural Reconstruction of 3D Pose With Perspective Crop Layers}},
  author        = {Yu, Frank and Salzmann, Mathieu and Fua, Pascal and Rhodin, Helge},
  booktitle     = {CVPR},
  year          = {2021},
}

@inproceedings{mirzaei2023spinnerf,
  title         = {{{SPIn-NeRF}: Multiview Segmentation and Perceptual Inpainting with Neural Radiance Fields}},
  author        = {Ashkan Mirzaei and Tristan Aumentado-Armstrong and Konstantinos G. Derpanis and Jonathan Kelly and
                  Marcus A. Brubaker and Igor Gilitschenski and Alex Levinshtein},
  booktitle     = {CVPR},
  year          = {2023},
}

@inproceedings{wang2024gscream,
  title         = {{{GScream}: Learning 3D Geometry and Feature Consistent Gaussian Splatting for Object Removal}},
  author        = {Wang, Yuxin and Wu, Qianyi and Zhang, Guofeng and Xu, Dan},
  booktitle     = {ECCV},
  year          = {2024},
}

@article{sautter20253dregen,
  title         = {{{3D-RE-GEN}: 3D Reconstruction of Indoor Scenes with a Generative Framework}},
  author        = {Tobias Sautter and Jan-Niklas Dihlmann and Hendrik P. A. Lensch},
  journal       = {arXiv preprint arXiv:2512.17459},
  year          = {2025},
}

@inproceedings{xiang2025trellis,
  title         = {{Structured 3D Latents for Scalable and Versatile 3D Generation}},
  author        = {Xiang, Jianfeng and Lv, Zelong and Xu, Sicheng and Deng, Yu and Wang, Ruicheng and Zhang, Bowen and
                  Chen, Dong and Tong, Xin and Yang, Jiaolong},
  booktitle     = {CVPR},
  year          = {2025},
}

@inproceedings{wu2025amodal3r,
  title         = {{Amodal3R: Amodal 3D Reconstruction from Occluded 2D Images}},
  author        = {Wu, Tianhao and Zheng, Chuanxia and Guan, Frank and Vedaldi, Andrea and Cham, Tat-Jen},
  booktitle     = {ICCV},
  year          = {2025},
}

@inproceedings{huang2025midi,
  title         = {{MIDI: Multi-Instance Diffusion for Single Image to 3D Scene Generation}},
  author        = {Huang, Zehuan and Guo, Yuan-Chen and An, Xingqiao and Yang, Yunhan and Li, Yangguang and Zou, Zi-Xin and
                  Liang, Ding and Liu, Xihui and Cao, Yan-Pei and Sheng, Lu},
  booktitle     = {CVPR},
  year          = {2025},
}

@inproceedings{dong2025copart,
  title         = {{From One to More: Contextual Part Latents for 3D Generation}},
  author        = {Dong, Shaocong and Ding, Lihe and Chen, Xiao and Li, Yaokun and Wang, Yuxin and Wang, Yucheng and
                  Wang, Qi and Kim, Jaehyeok and Gao, Chenjian and Huang, Zhanpeng and Wang, Zibin and Xue, Tianfan and
                  Xu, Dan},
  booktitle     = {ICCV},
  year          = {2025},
}

@inproceedings{zhao2025depr,
  title         = {{DepR: Depth Guided Single-view Scene Reconstruction with Instance-level Diffusion}},
  author        = {Zhao, Qingcheng and Zhang, Xiang and Xu, Haiyang and Chen, Zeyuan and Xie, Jianwen and Gao, Yuan and
                  Tu, Zhuowen},
  booktitle     = {ICCV},
  year          = {2025},
}

@inproceedings{ling2026iscene,
  title         = {{I-Scene: 3D Instance Models are Implicit Generalizable Spatial Learners}},
  author        = {Ling, Lu and Ge, Yunhao and Sheng, Yichen and Bera, Aniket},
  booktitle     = {CVPR},
  year          = {2026},
}

@inproceedings{yin20263dfixer,
  title         = {{3D-Fixer: Coarse-to-Fine In-place Completion for 3D Scenes from a Single Image}},
  author        = {Yin, Ze-Xin and Liu, Liu and Wang, Xinjie and Sui, Wei and Su, Zhizhong and Yang, Jian and Xie, Jin},
  booktitle     = {CVPR},
  year          = {2026},
}

@article{sun2026mirascene,
  title         = {{Mira-Scene: Pixel-Aligned Layouts for Generative 3D Scene Reconstruction}},
  author        = {Sun, Yang-Tian and Liu, Tianjia and Huang, Zehuan and Huang, Yi-Hua and Lyu, Xiaoyang and Yang, Ziyi and
                  Zou, Zi-Xin and Guo, Yuan-Chen and Cao, Yan-Pei and Qi, Xiaojuan},
  journal       = {arXiv preprint arXiv:2609.23796},
  year          = {2026},
}

@inproceedings{lin2026mix3r,
  title         = {{Mix3R: Mixing Feed-forward Reconstruction and Generative 3D Priors for Joint Multi-view Aligned 3D Reconstruction and Pose Estimation}},
  author        = {Lin, Siyou and Xue, Zhou and Zhang, Hongwen and An, Liang and Li, Dongping and Jiao, Shaohui and
                  Liu, Yebin},
  booktitle     = {SIGGRAPH},
  year          = {2026},
}

@inproceedings{chang2026reconviagen,
  title         = {{ReconViaGen: Towards Accurate Multi-view 3D Object Reconstruction via Generation}},
  author        = {Chang, Jiahao and Ye, Chongjie and Wu, Yushuang and Chen, Yuantao and Zhang, Yidan and Luo, Zhongjin and
                  Li, Chenghong and Zhi, Yihao and Han, Xiaoguang},
  booktitle     = {ICLR},
  year          = {2026},
}

@article{agarwal2026scenecomplete,
  title         = {{SceneComplete: Open-World 3D Scene Completion in Cluttered Real World Environments for Robot Manipulation}},
  author        = {Agarwal, Aditya and Singh, Gaurav and Sen, Bipasha and Lozano-P{\'{e}}rez, Tom{\'{a}}s and
                  Kaelbling, Leslie Pack},
  journal       = {IEEE Robotics and Automation Letters},
  year          = {2026},
  volume        = {11},
  number        = {1},
  pages         = {482--489},
  doi           = {10.1109/LRA.2025.3630884},
}

@inproceedings{fedele2026spacecontrol,
  title         = {{SpaceControl: Introducing Test-Time Spatial Control to 3D Generative Modeling}},
  author        = {Fedele, Elisabetta and Engelmann, Francis and Huang, Ian and Litany, Or and Pollefeys, Marc and
                  Guibas, Leonidas},
  booktitle     = {ICLR},
  year          = {2026},
}

@article{delafuente2026spaceflow,
  title         = {{SpaceFlow: Locally Controllable 3D Generation}},
  author        = {De La Fuente, Neil and Lafuente, Joan and Sayfiddinov, Mukhammadali and Scharitzer, Felicia and
                  Pollefeys, Marc and {\c{C}}elen, Ata and Deb Sarkar, Sayan and Fedele, Elisabetta},
  journal       = {arXiv preprint arXiv:2610.12399},
  year          = {2026},
}

@article{dihlmann2026arbor,
  title         = {{Arbor: Explicit Geometric Conditioning for Controllable 3D Asset Generation}},
  author        = {Dihlmann, Jan-Niklas and Engelhardt, Andreas and Donne, Simon and Lensch, Hendrik P. A. and
                  Boss, Mark},
  journal       = {arXiv preprint arXiv:2606.23514},
  year          = {2026},
}

@inproceedings{xia2026pointsto3d,
  title         = {{Points-to-3D: Structure-Aware 3D Generation with Point Cloud Priors}},
  author        = {Xia, Jiatong and Duan, Zicheng and van den Hengel, Anton and Liu, Lingqiao},
  booktitle     = {CVPR},
  year          = {2026},
}

@article{yao2025cast,
  title         = {{CAST: Component-Aligned 3D Scene Reconstruction from an RGB Image}},
  author        = {Kaixin Yao and Longwen Zhang and Xinhao Yan and Yan Zeng and Qixuan Zhang and Lan Xu and Wei Yang and
                  Jiayuan Gu and Jingyi Yu},
  journal       = {ACM TOG},
  year          = {2025},
}

@inproceedings{ma2026rest3d,
  title         = {{REST3D: Reconstructing Physically Stable 3D Scenes from a Single Image}},
  author        = {Ma, Xiaoxuan and Wang, Jiashun and Ugrinovic, Nicol\'{a}s and Litman, Yehonathan and Kitani, Kris},
  booktitle     = {SIGGRAPH Asia},
  year          = {2026},
}

@inproceedings{lee2026simuscene,
  title         = {{SimuScene: Simulation-Ready Compositional 3D Scene Reconstruction from a Single Image}},
  author        = {Inhee Lee and Sangwon Baik and Sungjoo Kim and Hyeonwoo Kim and Hyunsoo Cha and Hanbyul Joo},
  booktitle     = {NeurIPS},
  year          = {2026},
}

@article{yan2024phycage,
  title         = {{PhyCAGE: Physically Plausible Compositional 3D Asset Generation from a Single Image}},
  author        = {Han Yan and Mingrui Zhang and Yang Li and Chao Ma and Pan Ji},
  journal       = {arXiv preprint arXiv:2411.18548},
  year          = {2024},
}

@inproceedings{chen2025physgen3d,
  title         = {{PhysGen3D: Crafting a Miniature Interactive World from a Single Image}},
  author        = {Chen, Boyuan and Jiang, Hanxiao and Liu, Shaowei and Gupta, Saurabh and Li, Yunzhu and Zhao, Hao and
                  Wang, Shenlong},
  booktitle     = {CVPR},
  year          = {2025},
}

@inproceedings{huang2026sparcs,
  title         = {{Simulation-Ready Cluttered Scene Estimation via Physics-aware Joint Shape and Pose Optimization}},
  author        = {Wei-Cheng Huang and Jiaheng Han and Xiaohan Ye and Zherong Pan and Kris Hauser},
  booktitle     = {RSS},
  year          = {2026},
}

@inproceedings{wang2024dust3r,
  title         = {{DUSt3R: Geometric 3D Vision Made Easy}},
  author        = {Wang, Shuzhe and Leroy, Vincent and Cabon, Yohann and Chidlovskii, Boris and Revaud, Jerome},
  booktitle     = {CVPR},
  year          = {2024},
}

@inproceedings{geyer2024tokenflow,
  title         = {{TokenFlow: Consistent Diffusion Features for Consistent Video Editing}},
  author        = {Geyer, Michal and Bar Tal, Omer and Bagon, Shai and Dekel, Tali},
  booktitle     = {ICLR},
  year          = {2024},
}

@inproceedings{wang2019pnpdepth,
  title         = {{Plug-and-Play: Improve Depth Prediction via Sparse Data Propagation}},
  author        = {Wang, Tsun-Hsuan and Wang, Fu-En and Lin, Juan-Ting and Tsai, Yi-Hsuan and Chiu, Wei-Chen and
                  Sun, Min},
  booktitle     = {ICRA},
  year          = {2019},
}

@inproceedings{sofiiuk2020fbrs,
  title         = {{{F-BRS}: Rethinking Backpropagating Refinement for Interactive Segmentation}},
  author        = {Sofiiuk, Konstantin and Petrov, Ilia and Barinova, Olga and Konushin, Anton},
  booktitle     = {CVPR},
  year          = {2020},
}

@inproceedings{pan2025diga3d,
  title         = {{{DiGA3D}: Coarse-to-Fine Diffusional Propagation of Geometry and Appearance for Versatile 3D Inpainting}},
  author        = {Pan, Jingyi and Xu, Dan and Luo, Qiong},
  booktitle     = {ICCV},
  year          = {2025},
}

@inproceedings{mione4d2026,
  title         = {{{One4D}: Unified 4D Generation and Reconstruction via Decoupled LoRA Control}},
  author        = {Mi, Zhenxing and Wang, Yuxin and Xu, Dan},
  booktitle     = {ECCV},
  year          = {2026},
}

@inproceedings{fu20213dfront,
  title         = {{{3D-FRONT}: 3D Furnished Rooms with layOuts and semaNTics}},
  author        = {Huan Fu and Bowen Cai and Lin Gao and Ling-Xiao Zhang and Jiaming Wang and Cao Li and Qixun Zeng and
                  Chengyue Sun and Rongfei Jia and Binqiang Zhao and Hao Zhang},
  booktitle     = {ICCV},
  year          = {2021},
}

@inproceedings{yeshwanthliu2023scannetpp,
  title         = {{ScanNet++: A High-Fidelity Dataset of 3D Indoor Scenes}},
  author        = {Yeshwanth, Chandan and Liu, Yueh-Cheng and Nie{\ss}ner, Matthias and Dai, Angela},
  booktitle     = {Proceedings of the International Conference on Computer Vision ({ICCV})},
  year          = {2023},
}

@misc{openai2026chatgptimages,
  title         = {{Creating Images with {ChatGPT}}},
  author        = {{OpenAI}},
  howpublished  = {\url{https://openai.com/academy/image-generation/}},
  year          = {2026},
}

@article{li2026phi,
  title         = {{{$\phi$-Scene}: Physically Grounded Image-to-{3D} Scene Reconstruction}},
  author        = {Li, Haodong and Shao, Lulu and Lu, Haolin and Fu, Yu and Chen, Yen-Ru and Jain, Seemandhar and
                  Chandraker, Manmohan},
  journal       = {arXiv preprint arXiv:2606.21596},
  year          = {2026},
}

@inproceedings{hu2026axolotl3d,
  title         = {{Axolotl3D: a Unified Framework for Faithful 3D Shape Completion}},
  author        = {Hu, Anita and Shugrina, Maria},
  booktitle     = {ECCV},
  year          = {2026},
}

@inproceedings{makoviychuk2021isaac,
  title         = {{Isaac Gym}: High Performance GPU Based Physics Simulation for Robot Learning},
  author        = {Makoviychuk, Viktor and Wawrzyniak, Lukasz and Guo, Yunrong and Lu, Michelle and Storey, Kier and Macklin, Miles and Hoeller, David and Rudin, Nikita and Allshire, Arthur and Handa, Ankur and State, Gavriel},
  booktitle     = {NeurIPS Datasets and Benchmarks},
  year          = {2021},
}
}

\clearpage
\renewcommand*{\theHsection}{supp.\arabic{section}}
\renewcommand*{\theHfigure}{supp.\arabic{figure}}
\renewcommand*{\theHtable}{supp.\arabic{table}}
\setcounter{section}{0}
\setcounter{figure}{0}
\setcounter{table}{0}

\renewcommand{\thesection}{\Alph{section}}
\renewcommand{\thesubsection}{\thesection.\arabic{subsection}}
\renewcommand{\thesubsubsection}{\thesubsection.\arabic{subsubsection}}
\renewcommand{\thetable}{\Alph{table}}
\renewcommand{\thefigure}{\Alph{figure}}

\twocolumn[{
    \centering
    \Large
    \textbf{\thetitle}\\
    \vspace{0.5em}Supplementary Material \\
    \vspace{1.0em}
    \par
    \begin{minipage}{\textwidth}
        \normalfont\normalsize
        \centering
        \includegraphics[width=\textwidth]{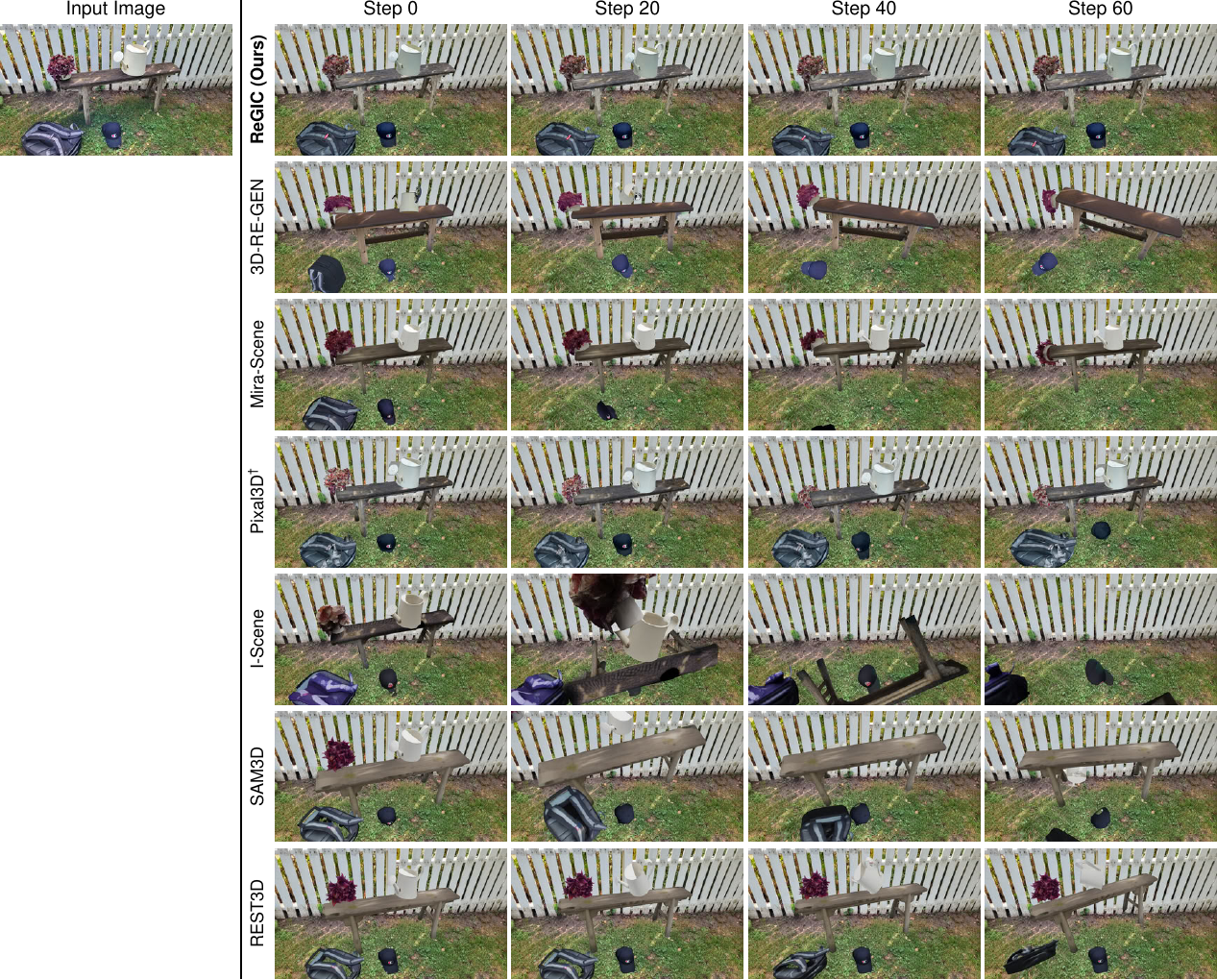}
        \captionsetup{hypcap=false}
        \captionof{figure}{\textbf{Physical Simulation on SPIn-NeRF \#10.} We show the input image and fixed-view renderings at simulation steps 0, 20, 40, and 60, corresponding to 0, $1/3$, $2/3$, and 1 second, respectively.}
        \label{fig:supp_real}
        \par\vspace*{1.5em}
    \end{minipage}
}]

\begin{figure*}[!t]
  \centering
  \includegraphics[width=.86\textwidth]{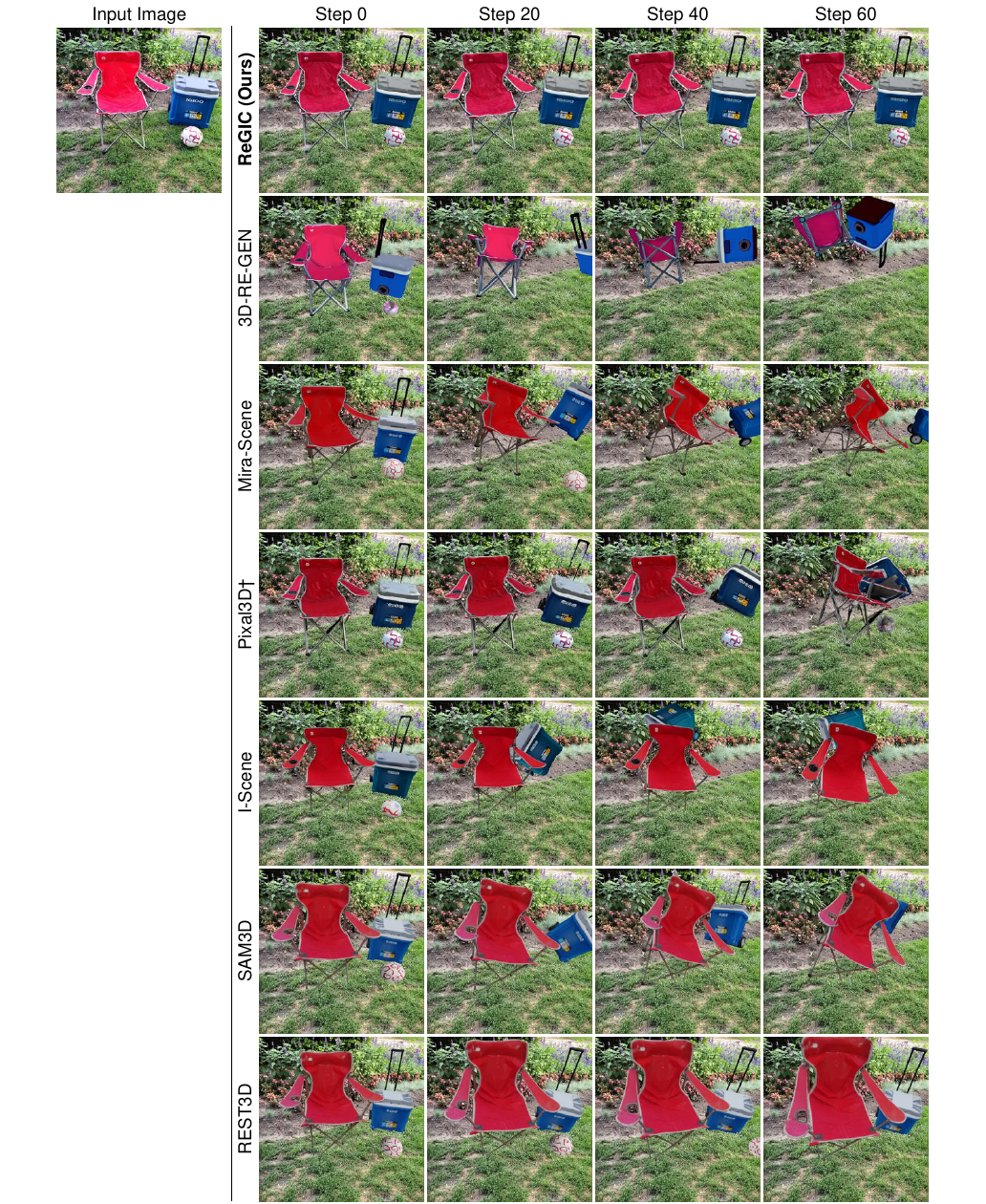}
  \caption{\textbf{Physical Simulation on SPIn-NeRF \#12.} We use the same simulation steps as in Figure~\ref{fig:supp_real}.}
  \label{fig:supp_spinnerf_chair}
\end{figure*}

\begin{figure*}[!t]
  \centering
  \includegraphics[width=\textwidth]{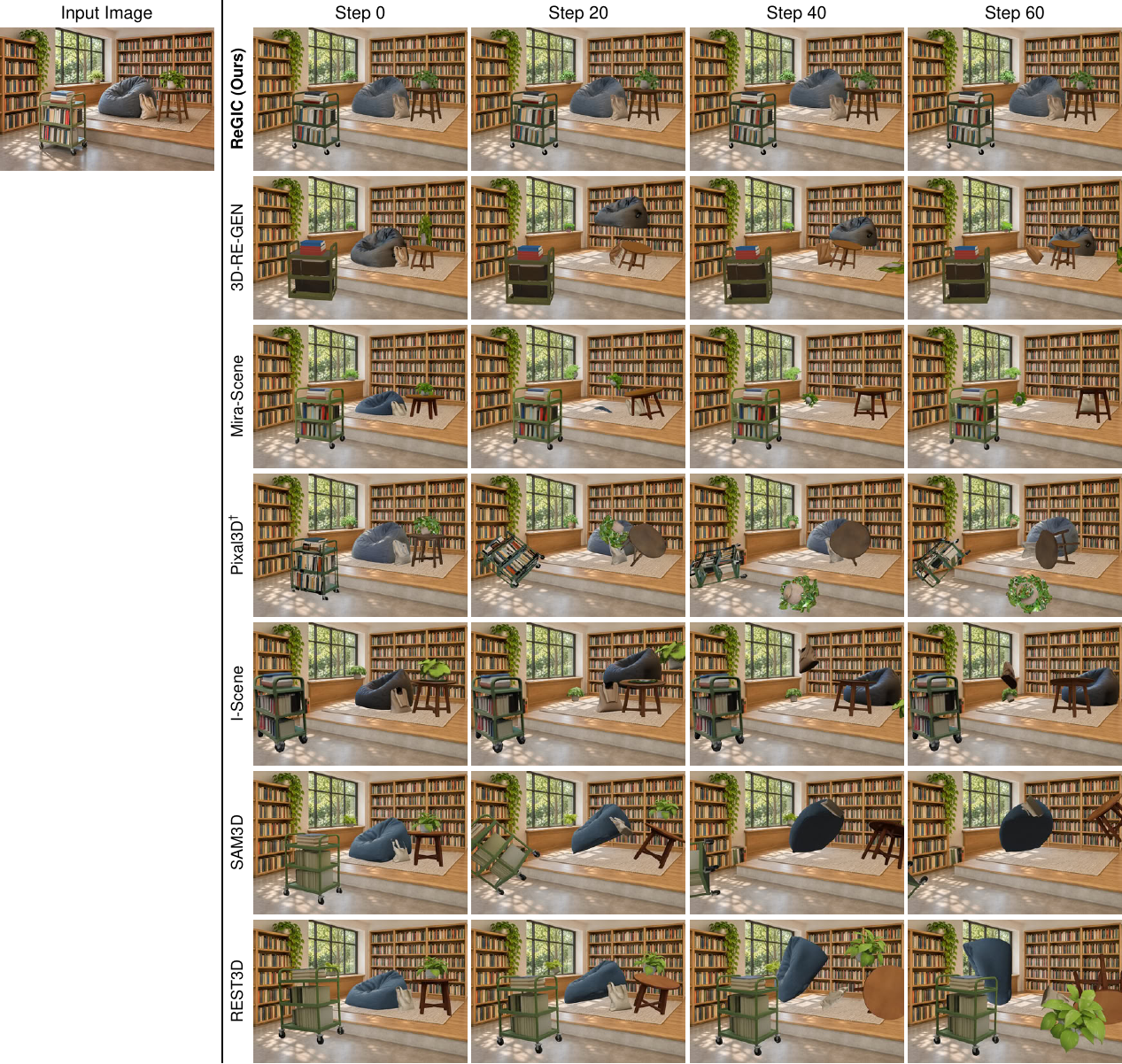}
  \caption{\textbf{Physical Simulation on Library (Custom Dataset).} The simulation protocol follows Figure~\ref{fig:supp_real}.}
  \label{fig:supp_generated}
\end{figure*}

\begin{figure*}[!t]
  \centering
  \includegraphics[width=\textwidth]{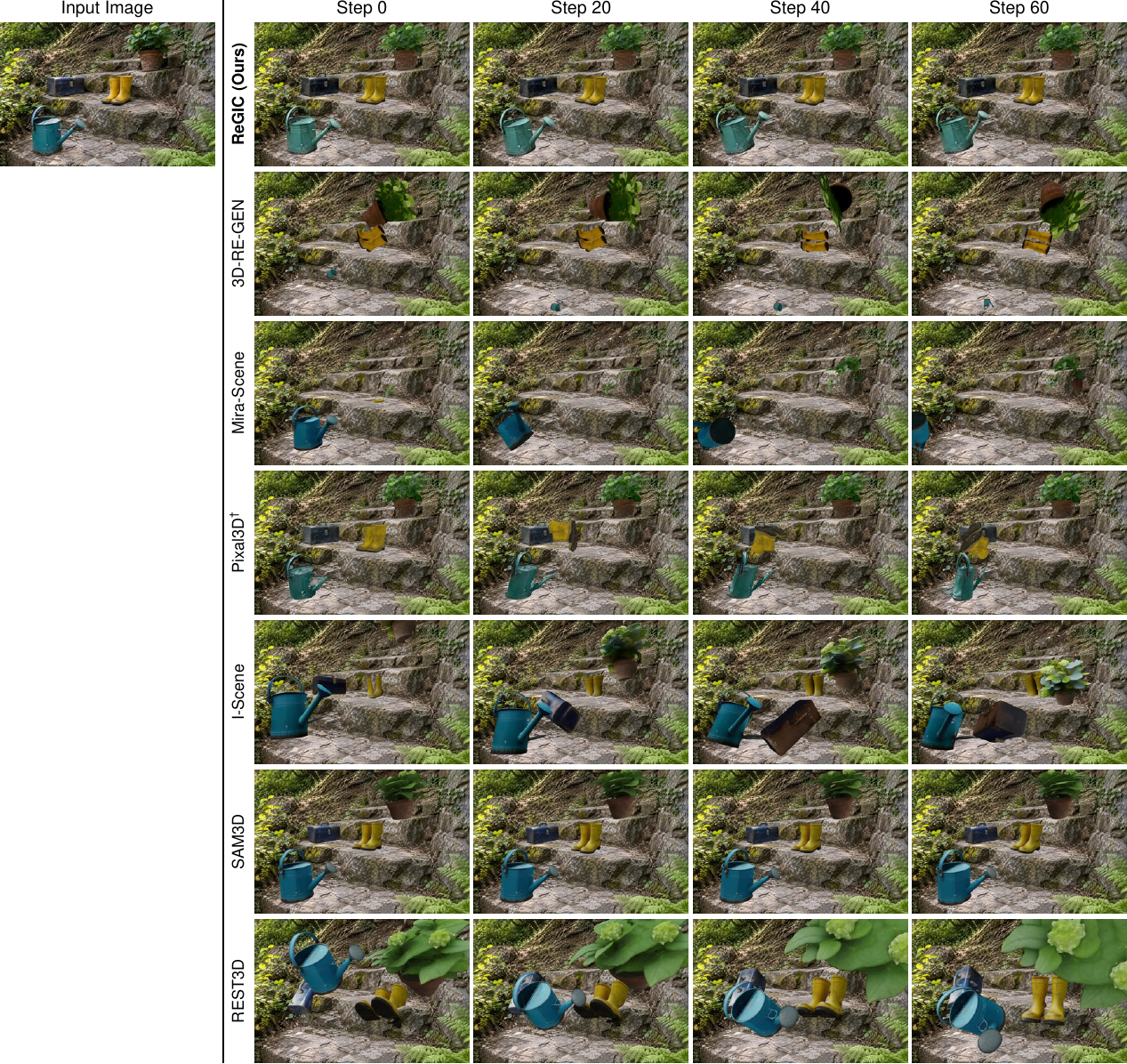}
  \caption{\textbf{Physical Simulation on Mountain (Custom Dataset).} The simulation protocol follows Figure~\ref{fig:supp_real}.}
  \label{fig:supp_stone_steps}
\end{figure*}

\begin{figure*}[!t]
  \centering
  \includegraphics[width=\textwidth]{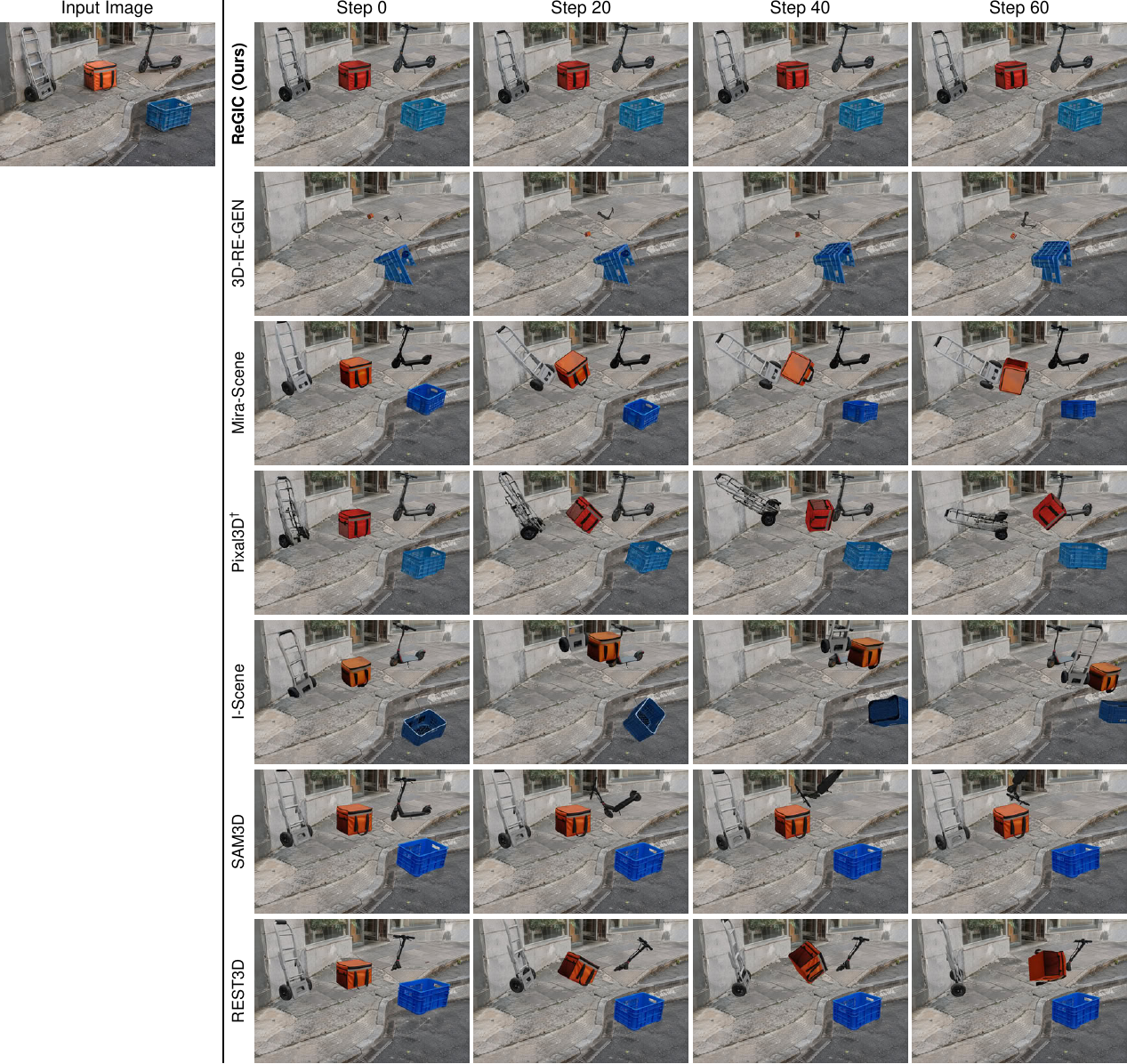}
  \caption{\textbf{Physical Simulation on Street (Custom Dataset).} The simulation protocol follows Figure~\ref{fig:supp_real}.}
  \label{fig:supp_street}
\end{figure*}

\section*{Overview}
This supplementary material provides:
\begin{itemize}
    \setlength{\itemsep}{0pt}
    \setlength{\parskip}{0pt}
    \item Evaluation on realistic inputs (Section~\ref{sec:supp_real}).
    \item Analysis of RGG and TRIC (Section~\ref{sec:supp_reciprocal}).
    \item Additional evaluation on 3D-FRONT (Section~\ref{sec:supp_front}).
    \item Analysis of camera adaptation (Section~\ref{sec:supp_camera}).
    \item Reconstruction settings (Section~\ref{sec:supp_configuration}).
    \item A limitation of image layering (Section~\ref{sec:supp_limitations}).
\end{itemize}
The \href{https://stevejaehyeok.github.io/ReGIC_page/}{project webpage} provides object-level editing videos, synchronized physics replays, and interactive TRIC and RGG visualizations.

\section{Reconstruction and Physical Stability on Realistic Inputs}
\label{sec:supp_real}
\label{sec:supp_video_demo}

\noindent\textbf{Evaluation Protocol.}
We compare seven methods on SPIn-NeRF \#10 and \#12~\cite{mirzaei2023spinnerf} and three synthesized photorealistic scenes from the Custom Dataset (Library, Mountain, and Street). Figures~\ref{fig:supp_real}--\ref{fig:supp_street} show fixed-view renderings during one second of physical simulation. Table~\ref{tab:supp_realistic_physics} reports scene-wise averages within each dataset. Source-view IoU uses reviewed target masks restricted to the pixels visible in the original image. Within each scene, we simulate all methods' reconstructed objects against the same static predicted background in a common coordinate frame. We estimate the gravity direction via RANSAC plane fitting on predicted background points within reviewed ground masks. We apply no ground-truth scale calibration or additional scale fitting at evaluation time. A target is stable if its translation after one second is at most 0.1 predicted scene units and its rotation is at most 0.1\,rad. Drift and peak linear speed are expressed in predicted scene units and predicted scene units per second, respectively.

\begin{table*}[!t]
\centering
\caption{\textbf{Source-View Agreement and Physical Stability on Realistic Inputs.}
We use Library, Mountain, and Street from the Custom Dataset and scenes \#10 and \#12 from the SPIn-NeRF dataset~\cite{mirzaei2023spinnerf}. All methods have identical visible-target counts, and we report scene-wise means, including means of per-scene peak speeds. Source IoU, collision, and stability are percentages. Drift is in predicted units (u), linear speed in u/s, and angular speed in rad/s. Bold and underlined values indicate the best and second-best distinct scores.}
\label{tab:supp_realistic_physics}
\begingroup
\centering\footnotesize
\renewcommand{\arraystretch}{1.15}
\begin{tabular}{@{}clcccccc}
\toprule
& Method & Source IoU $\uparrow$ & Collision $\downarrow$ & Stable $\uparrow$ & Mean Drift $\downarrow$ & Peak Speed $\downarrow$ & Peak Ang. Speed $\downarrow$ \\
\midrule
\multirow{7}{*}[-0.25\lightrulewidth]{\rotatebox[origin=c]{90}{\textbf{Custom Dataset}}}
& SAM~3D & 66.42 & 22.22 & 8.33 & \underline{0.5199} & 6.2253 & 8.4215 \\
& Pixal3D$^{\dagger}$ & \underline{87.10} & 22.22 & \underline{25.00} & 0.5471 & \underline{4.0266} & 9.5615 \\
& I-Scene & 38.20 & \underline{11.11} & 5.56 & 1.0597 & 7.1808 & \underline{8.0102} \\
& REST3D & 27.87 & \textbf{0.00} & 0.00 & 0.5918 & 5.0205 & 8.0940 \\
& Mira-Scene & 37.86 & 22.22 & 13.89 & 1.3196 & 6.4011 & 9.9407 \\
& 3D-RE-GEN & 30.47 & 22.22 & 0.00 & 0.8266 & 5.9864 & 91.7032 \\
\noalign{\vskip-\aboverulesep}
\cmidrule[\lightrulewidth]{2-8}
\noalign{\vskip-\belowrulesep}
& \textbf{ReGIC (Ours)} & \textbf{96.99} & \textbf{0.00} & \textbf{80.56} & \textbf{0.0348} & \textbf{1.0405} & \textbf{1.0014} \\
\midrule
\multirow{7}{*}[-0.25\lightrulewidth]{\rotatebox[origin=c]{90}{\textbf{SPIn-NeRF Dataset}}}
& SAM~3D & 71.73 & 40.00 & 0.00 & 1.3414 & 7.1499 & \underline{10.1403} \\
& Pixal3D$^{\dagger}$ & \underline{90.74} & \textbf{0.00} & \underline{10.00} & \underline{0.2897} & 4.0650 & 12.9455 \\
& I-Scene & 74.51 & \underline{30.00} & 0.00 & 1.9929 & 7.8081 & 10.6597 \\
& REST3D & 39.74 & \textbf{0.00} & \underline{10.00} & 0.3023 & \underline{3.9525} & 14.8430 \\
& Mira-Scene & 71.05 & \underline{30.00} & 0.00 & 1.1117 & 5.3211 & 27.3961 \\
& 3D-RE-GEN & 63.14 & \textbf{0.00} & 0.00 & 1.8003 & 8.5335 & 10.6667 \\
\noalign{\vskip-\aboverulesep}
\cmidrule[\lightrulewidth]{2-8}
\noalign{\vskip-\belowrulesep}
& \textbf{ReGIC (Ours)} & \textbf{97.92} & \textbf{0.00} & \textbf{80.00} & \textbf{0.0342} & \textbf{0.4918} & \textbf{1.8975} \\
\bottomrule
\end{tabular}
\endgroup
\end{table*}

\noindent\textbf{SPIn-NeRF \#10.}
In Figure~\ref{fig:supp_real}, I-Scene exhibits substantial displacement and overturning of the bench, whereas ReGIC better preserves the supported objects. After simulation, 3 of 5 targets remain stable with ReGIC, compared with at most 1 for any baseline.

\noindent\textbf{SPIn-NeRF \#12.}
Figure~\ref{fig:supp_spinnerf_chair} illustrates the distinction between collision avoidance and physical stability. Although all methods are initially free of inter-object collisions, the baselines exhibit substantial motion. All three targets remain stable with ReGIC, whereas none remain stable with any baseline.

\noindent\textbf{Library.}
Figure~\ref{fig:supp_generated} evaluates reconstruction with multiple support elevations. Pixal3D$^{\dagger}$ exhibits tipping of the cart, while REST3D exhibits rotation of the seat. ReGIC better preserves the initial arrangement, with 4 of 6 targets remaining stable versus at most 1 for any baseline.

\noindent\textbf{Mountain.}
Figure~\ref{fig:supp_stone_steps} evaluates non-planar support geometry that cannot be represented by a single ground plane. REST3D~\cite{ma2026rest3d} and Mira-Scene~\cite{sun2026mirascene} use planar support approximations in their native pipelines, and both yield zero stable targets in this example. I-Scene~\cite{ling2026iscene} exhibits object misplacement even before simulation. ReGIC accounts for the reconstructed support geometry, retaining 3 of 4 stable targets, compared with at most 2 for any baseline.

\noindent\textbf{Street.}
Figure~\ref{fig:supp_street} further evaluates stability with discontinuous support elevations and non-upright object configurations. ReGIC preserves the lean of the hand truck and the placement of the crate, while competing methods exhibit tipping or displacement. All four targets remain stable with ReGIC, compared with at most one for any baseline, despite zero initial inter-object collisions for all methods.

\noindent\textbf{Quantitative Results.}
ReGIC achieves the highest source-view IoU and stability and the lowest drift and peak speeds on both datasets. Its mean stability reaches 80.00\% on SPIn-NeRF and 80.56\% on the Custom Dataset, compared with the best competing scores of 10.00\% and 25.00\%, respectively.

\noindent\textbf{Interactive Editing.}
The project webpage presents object translation, rotation, scaling, duplication, and removal on reconstructed scenes from the Custom Dataset, SPIn-NeRF, and ScanNet++~\cite{yeshwanthliu2023scannetpp}, together with physics replays.

\section{Effect of Reciprocal Guidance and Image-Layer Coupling}
\label{sec:supp_reciprocal}

\begin{table}[!t]
\centering
\caption{\textbf{Effect of Object-to-Scene Guidance.} Scene-wise means over 80 3D-FRONT scenes. W/T/L denotes the number of wins, ties, and losses of ReGIC relative to One-way + TRIC. CD and drift are in cm. F denotes F@5cm; F, collision, and stability are percentages.}
\label{tab:supp_reciprocal_paired}
\begingroup
\fontsize{9}{10.5}\selectfont
\setlength{\tabcolsep}{3pt}
\renewcommand{\arraystretch}{1.15}
\begin{tabular*}{\linewidth}{@{\extracolsep{\fill}}lccc@{}}
\toprule
Metric & One-way & ReGIC & W/T/L \\
\midrule
GT-ICP CD $\downarrow$ & 4.68 & 4.57 & 42/0/38 \\
GT-ICP F $\uparrow$ & 73.54 & 74.38 & 45/0/35 \\
Post GT-ICP F $\uparrow$ & 65.45 & 67.15 & 35/0/45 \\
Post native F $\uparrow$ & 22.56 & 21.95 & 32/0/48 \\
Collision $\downarrow$ & 2.71 & 0.63 & 2/78/0 \\
Stability $\uparrow$ & 83.54 & 84.48 & 12/57/11 \\
Drift $\downarrow$ & 3.88 & 3.64 & 38/0/42 \\
\bottomrule
\end{tabular*}
\endgroup
\end{table}

\noindent\textbf{Image-Layer Coupling.}
Scale alignment alone cannot resolve inconsistent depth predictions on shared surfaces. Before RGG and under identical scale alignment, TRIC reduces layer-to-background FoV disagreement from $2.585^\circ$ to $0.250^\circ$ and shared-surface relative depth error from 0.0132 to 0.0025 over 80 image-layer stacks. For each eligible layer pair, we measure the distance between corresponding aligned 3D points divided by their mean distance to the camera. We average over valid pixels that remain unchanged between the two layers, then equally over layer pairs and scenes. Scale fitting and consistency evaluation use disjoint sets of $16\!\times\!16$ checkerboard tiles. Overall layer depth error changes little, while hidden-background error increases slightly. TRIC thus primarily improves cross-layer consistency, providing a more coherent reference for object placement and refinement. The synchronized point-map viewer and token-routing animation on the project webpage illustrate this effect.

\noindent\textbf{Reciprocal Geometry Guidance.}
One-way + TRIC guides object generation without correcting the guiding point maps using object priors. ReGIC instead refines these maps using scale-invariant object-relative depths while preserving the surrounding context. Table~\ref{tab:supp_reciprocal_paired} isolates this additional guidance over 80 3D-FRONT scenes. Post-simulation GT-ICP F@5cm increases from 65.45\% to 67.15\%, despite improving in only 35 scenes. Collision decreases from 2.71\% to 0.63\%, with two scenes improving and 78 unchanged. Stability increases modestly (83.54\% to 84.48\%), while post-simulation native F@5cm decreases from 22.56\% to 21.95\%. The gains therefore reflect improvements in aggregate rather than uniform improvements across scenes or metrics.

\begin{figure}[!t]
  \centering
  \includegraphics[width=\columnwidth]{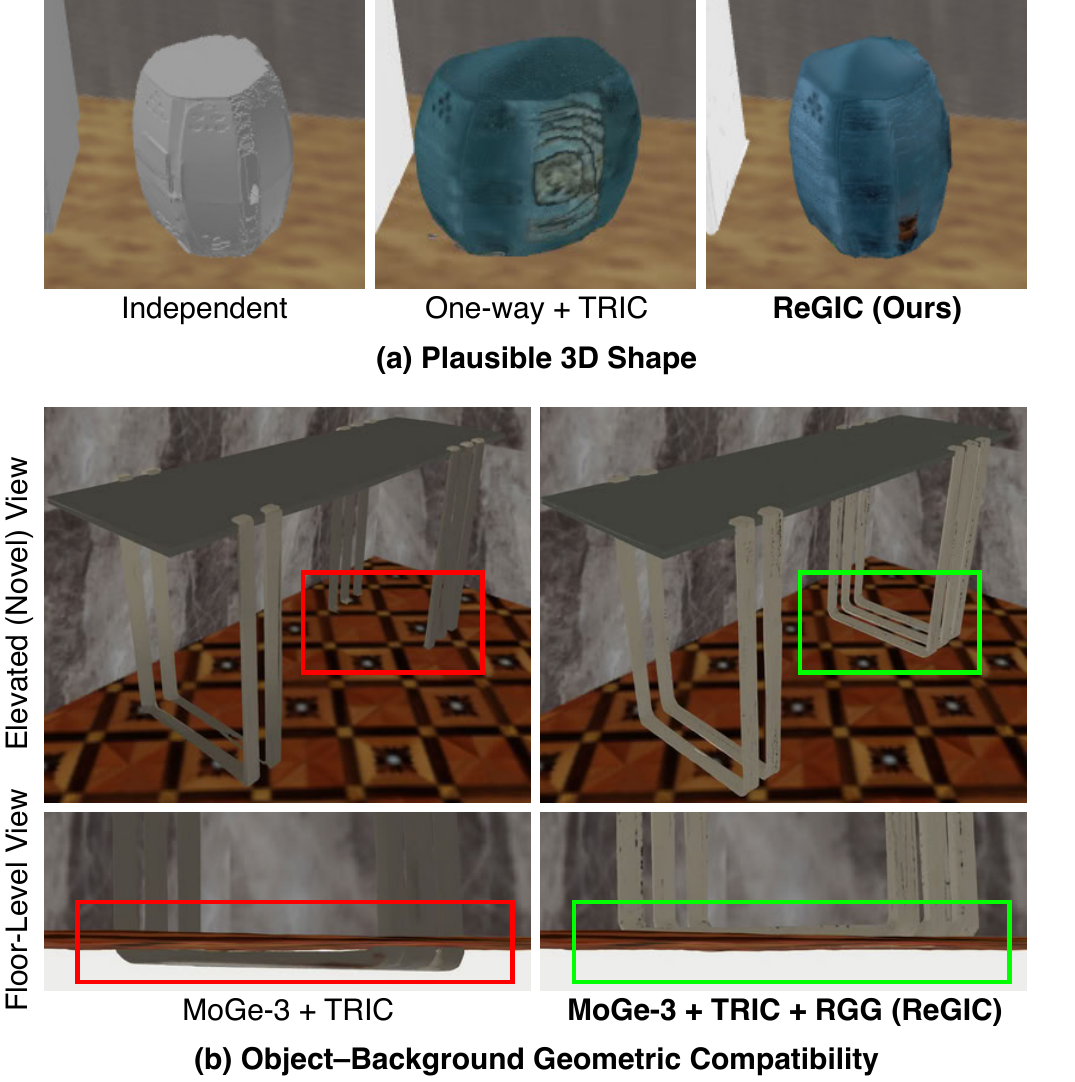}
  \caption{\textbf{Effects of RGG on Object Shape and Object--Background Compatibility.} (a) One-way + TRIC produces an outward bulge that is reduced by reciprocal guidance. (b) With TRIC alone, the lower rails penetrate the reconstructed floor; adding RGG reduces the discrepancy. Both reconstructions in (b) precede background-clearance postprocessing.}
  \label{fig:supp_rgg_effects}
\end{figure}

\begin{table*}[!t]
\caption{\textbf{Geometry under Shared Scale Calibration on 3D-FRONT.} CD is reported in cm, while F@5cm and B-IoU are in \%. Bold and underlined values indicate the best and second-best distinct scores.}
\label{tab:front80_native_supp}
\centering\footnotesize
\setlength{\tabcolsep}{2.1pt}
\renewcommand{\arraystretch}{1.15}
\begin{tabularx}{\linewidth}{@{}l*{12}{>{\centering\arraybackslash}X}}
\toprule
& \multicolumn{6}{c}{Native Baseline Inputs} & \multicolumn{6}{c}{Shared Layer Inputs} \\
\cmidrule(lr){2-7}\cmidrule(l){8-13}
& \multicolumn{3}{c}{Initial} & \multicolumn{3}{c}{After 1 s} & \multicolumn{3}{c}{Initial} & \multicolumn{3}{c}{After 1 s} \\
\cmidrule(lr){2-4}\cmidrule(lr){5-7}\cmidrule(lr){8-10}\cmidrule(l){11-13}
Method & CD $\downarrow$ & F@5cm $\uparrow$ & B-IoU $\uparrow$ & CD $\downarrow$ & F@5cm $\uparrow$ & B-IoU $\uparrow$ & CD $\downarrow$ & F@5cm $\uparrow$ & B-IoU $\uparrow$ & CD $\downarrow$ & F@5cm $\uparrow$ & B-IoU $\uparrow$ \\
\midrule
MIDI~\cite{huang2025midi} & 19.94 & \underline{19.15} & 35.21 & 38.69 & 14.70 & 29.39 & 21.17 & 18.53 & 34.17 & 39.34 & 14.26 & 28.07 \\
DepR$^\ddagger$~\cite{zhao2025depr} & 18.61 & 17.51 & 34.93 & 37.06 & 12.22 & 27.63 & 18.96 & 17.52 & 34.13 & 48.02 & 11.93 & 25.38 \\
SAM~3D$^\dagger$~\cite{sam3dteam2025sam3d} & 19.53 & 18.34 & 31.57 & 58.59 & 11.88 & 22.09 & 18.47 & 18.48 & 33.12 & 37.99 & 13.02 & 23.00 \\
I-Scene~\cite{ling2026iscene} & 21.99 & 18.40 & 34.34 & 52.81 & 12.74 & 24.51 & 26.50 & 17.61 & 33.78 & 49.45 & 12.17 & 24.97 \\
3D-Fixer~\cite{yin20263dfixer} & \underline{17.99} & 17.76 & \underline{35.63} & 38.10 & 12.54 & 28.50 & 17.90 & 18.11 & 37.22 & 40.47 & 12.08 & 29.68 \\
REST3D~\cite{ma2026rest3d} & 24.89 & 17.91 & 31.10 & 47.32 & 13.09 & 24.70 & 23.57 & \underline{18.61} & 32.25 & 45.43 & 13.49 & 24.55 \\
Pixal3D$^\dagger$~\cite{li2026pixal3d} & 21.19 & 18.11 & 34.21 & \underline{31.50} & \underline{16.07} & \underline{31.41} & 21.19 & 18.11 & 34.21 & 31.50 & \underline{16.07} & 31.41 \\
3D-RE-GEN~\cite{sautter20253dregen} & 21.53 & 16.92 & 35.43 & 49.83 & 11.73 & 27.46 & 50.07 & 17.55 & \underline{37.44} & 81.17 & 12.09 & 28.63 \\
Mira-Scene~\cite{sun2026mirascene} & 22.04 & 16.87 & 33.34 & 33.83 & 14.67 & 28.22 & \underline{17.87} & 18.43 & 36.66 & \underline{30.60} & 15.63 & \underline{31.85} \\
\specialrule{\lightrulewidth}{0pt}{0pt}
\textbf{ReGIC} & \textbf{15.09} & \textbf{23.28} & \textbf{41.30} & \textbf{16.27} & \textbf{21.95} & \textbf{40.19} & \textbf{15.09} & \textbf{23.28} & \textbf{41.30} & \textbf{16.27} & \textbf{21.95} & \textbf{40.19} \\
\bottomrule
\end{tabularx}
\end{table*}

\begin{figure*}[!t]
  \centering
  \includegraphics[width=.90\textwidth]{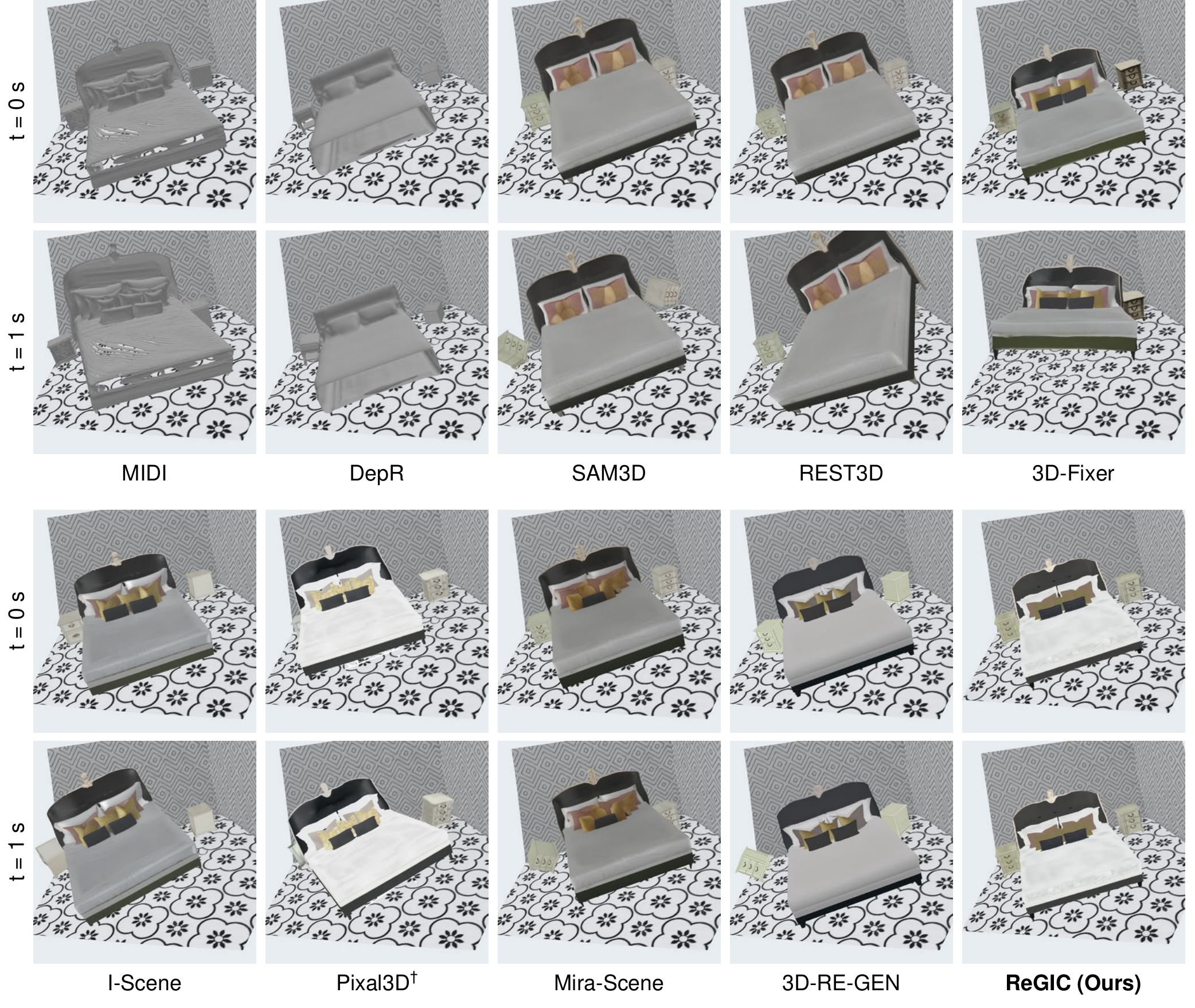}
  \caption{\textbf{Shared-Layer Reconstruction on 3D-FRONT \#38.} For each method, we show the initial reconstruction (top) and its state after one second of simulation (bottom). MIDI and DepR are visualized without foreground textures.}
  \label{fig:supp_bed}
\end{figure*}

\begin{figure*}[!t]
  \centering
  \includegraphics[width=.90\textwidth]{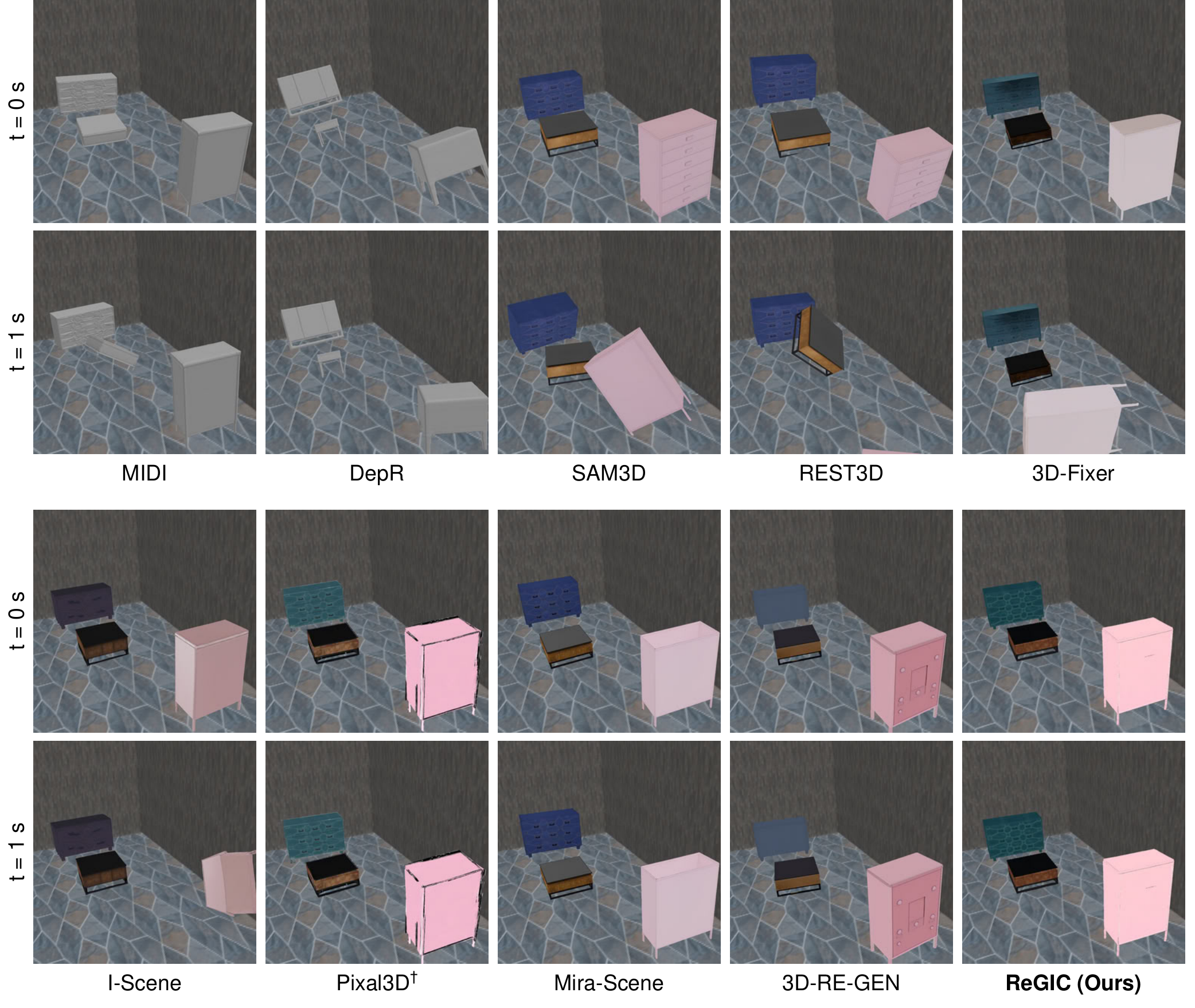}
  \caption{\textbf{Shared-Layer Reconstruction on 3D-FRONT \#63.} We follow the visualization protocol of Figure~\ref{fig:supp_bed}.}
  \label{fig:supp_storage}
\end{figure*}

\begin{figure*}[tp]
  \centering
  \includegraphics[width=\textwidth,height=0.89\textheight,keepaspectratio]{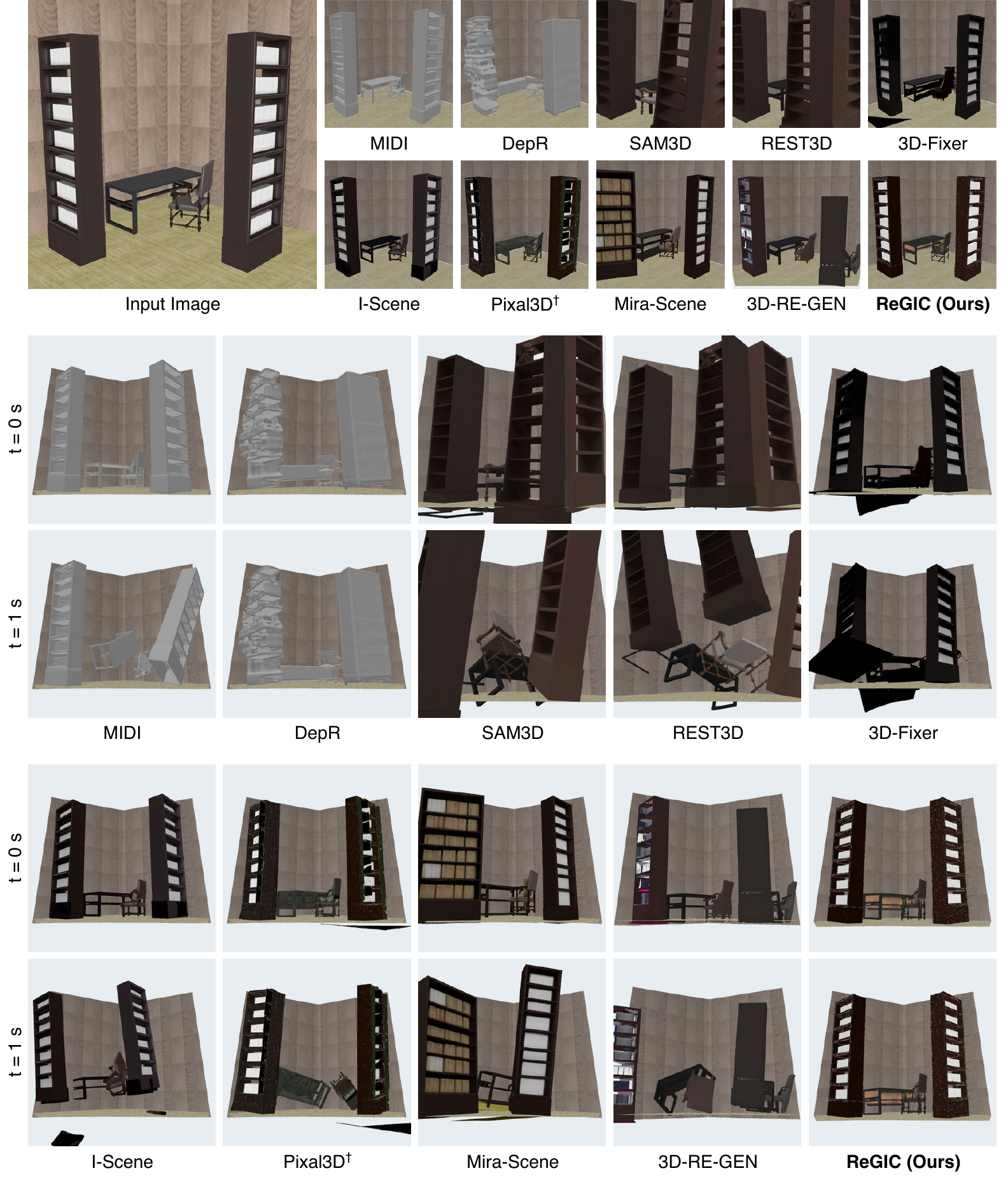}
  \caption{\textbf{Qualitative Reconstruction and Physical Simulation on 3D-FRONT.}
  The upper panels show the input image and source-view renderings of the reconstructed scenes.
  The lower panels show each reconstruction initially and after one second of simulation.
  Several competing reconstructions undergo substantial changes in object pose or arrangement.
  ReGIC preserves upright shelving and the desk--chair arrangement in this example.}
  \label{fig:qualitative}
\end{figure*}

\begin{figure*}[!t]
  \centering
  \includegraphics[width=\textwidth]{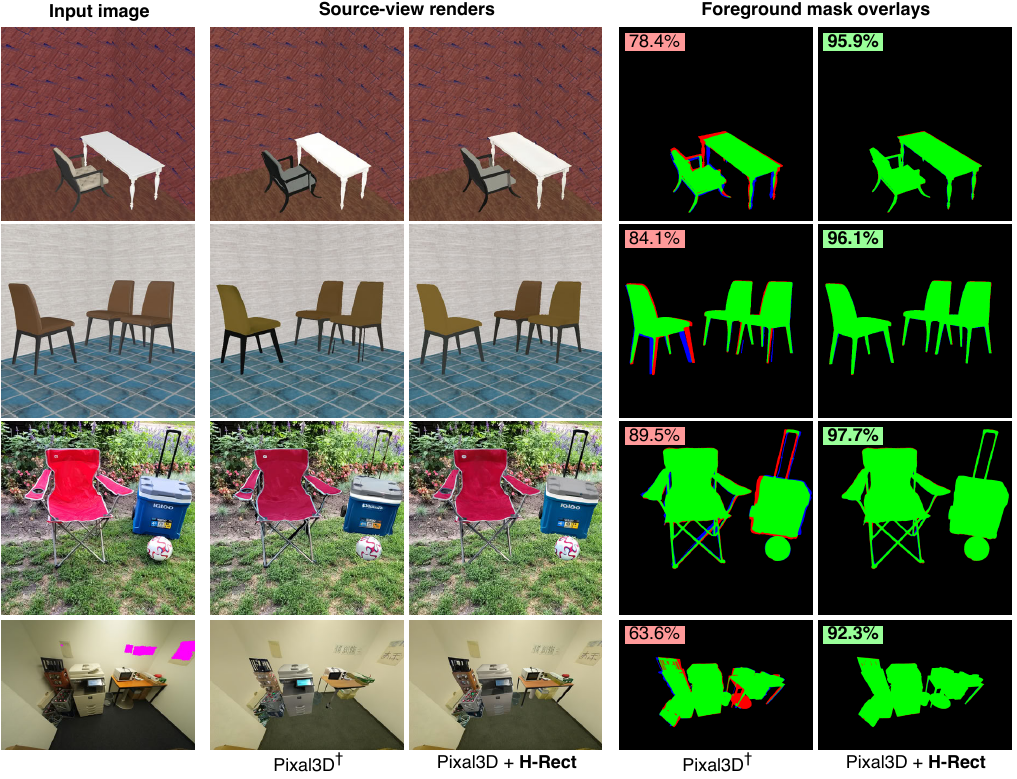}
  \caption{\textbf{Effect of Homography Rectification on Object Generation.} We compare Pixal3D$^{\dagger}$ (Crop-K) and Pixal3D + H-Rect. Mask overlays indicate input-only (red), intersection (green), render-only (blue), and background (black) pixels. Percentages denote mean per-instance source-view mask IoU computed on the full image.}
  \label{fig:homography_rectification_qualitative}
\end{figure*}

\begin{figure}[!t]
  \centering
  \includegraphics[width=\columnwidth]{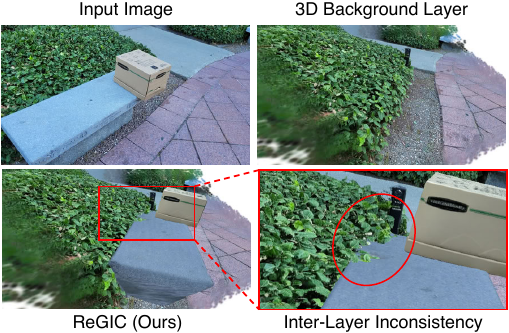}
  \caption{\textbf{Inter-Layer Inconsistency from Image Completion.} In this SPIn-NeRF example, completed background foliage overlaps the visible bench after layer assembly, as highlighted in the inset.}
  \label{fig:supp_layering}
\end{figure}

\noindent\textbf{Object--Scene Compatibility.}
Figure~\ref{fig:supp_rgg_effects}(a) illustrates a potential drawback of one-way guidance: inaccurate guiding geometry can distort object shape. Reciprocal refinement reduces native object CD from 20.14 to 17.73\,cm, although Independent achieves a lower CD of 16.42\,cm. Both guided variants translate less than 10\,cm, but reciprocal guidance reduces angular displacement from 0.221 to 0.044\,rad, satisfying the stability criterion. In Figure~\ref{fig:supp_rgg_effects}(b), adding RGG reduces floor penetration with TRIC held fixed, even before the final background-clearance correction.

\noindent\textbf{Complementarity of TRIC and RGG.}
TRIC improves the cross-layer geometric reference, while RGG reconciles object shape with scene-derived constraints. Neither component alone improves mean stability over Independent (82.94\%) in the main-paper ablation, whereas their combination reaches 84.48\%. These complementary effects provide a geometric interpretation of the improved configuration retention observed in Section~\ref{sec:supp_real}.

\section{Additional Evaluation on 3D-FRONT}
\label{sec:supp_front}
\label{sec:native_eval}

\noindent\textbf{Input Settings.}
We evaluate 80 MIDI-preprocessed 3D-FRONT test scenes~\cite{fu20213dfront,huang2025midi} with native baseline inputs and identical shared layer inputs. The native-input files provide the source RGB image and ground-truth visible instance masks. The shared-layer files provide the generated layers and their corresponding masks. ReGIC and Pixal3D$^{\dagger}$ use shared layers in both settings. $^{\dagger}$ and $^{\ddagger}$ denote scene adaptations and guided DepR, respectively.

\noindent\textbf{Physical Evaluation.}
All methods use the same simulation settings.
Objects start at rest in a static reconstructed background.
We use Isaac Gym~\cite{makoviychuk2021isaac} with the GPU PhysX backend, gravity $(0,-9.8,0)$ in the dataset's world frame, a time step of $1/60$\,s, and two substeps.
Simulation runs for 60 steps without presettling.
The solver uses six position iterations and one velocity iteration.
Convex decomposition uses a resolution of four million, at most 256 hulls per object and 64 vertices per hull.
Collision counts the fraction of targets intersecting another target at initialization; drift measures endpoint translation.
Stability requires translation $\leq 0.1$\,m and rotation $\leq 0.1$\,rad.

\noindent\textbf{Native Geometry.}
We evaluate native geometry using one scale per scene, calibrated from the independent MoGe-3~\cite{kong2026moge3} prediction and ground-truth input depth, shared across methods. GT-ICP instead fits a single scene-wide similarity transform to each initial foreground reconstruction, reusing it at the endpoint to retain the effect of object motion. Both the input-derived scale calibration and GT-ICP are used only for geometry scoring; they do not change the simulation scene or source-view IoU.

CD (mean of the two directed, unsquared nearest-surface distances), F@5cm, and axis-aligned 3D bounding-box IoU are averaged over targets and then scenes. Native-input 3D-RE-GEN covers 80 scenes for initial native geometry and 78 for complete physics and GT-ICP results; all other rows cover 80.

\noindent\textbf{Geometric Accuracy and Retention.}
ReGIC ranks first in all twelve metric columns of Table~\ref{tab:front80_native_supp}. Its advantage persists without GT-ICP and with the same completed image layers. Under shared layer inputs, its native CD gap to the closest baseline (Mira-Scene) widens from 2.78 to 14.33\,cm after simulation, indicating superior configuration retention beyond initial geometric accuracy.

\noindent\textbf{Qualitative Comparisons.}
Figure~\ref{fig:qualitative} also shows a shelving and desk scene from the source and simulation viewpoints. Figures~\ref{fig:supp_bed} and~\ref{fig:supp_storage} use shared layer inputs. MIDI and DepR retain geometry-only foregrounds; SAM~3D and REST3D use textures sampled from Gaussian reconstructions. Textured surfaces also supply collision geometry.

\noindent\textbf{3D-FRONT \#38.}
In Figure~\ref{fig:supp_bed}, REST3D and I-Scene exhibit substantial pose changes despite initial GT-ICP F@5cm scores comparable to those of ReGIC and Mira-Scene (77.04--78.44\%). ReGIC retains three stable targets (1.99\,cm drift, 72.62\% endpoint F@5cm), showing that comparable initial surface accuracy need not imply comparable stability.

\noindent\textbf{3D-FRONT \#63.}
In Figure~\ref{fig:supp_storage}, Pixal3D$^{\dagger}$, Mira-Scene, 3D-RE-GEN, and ReGIC all retain three stable targets. ReGIC has lower mean drift (0.84\,cm versus 1.19--2.51\,cm), indicating tighter configuration retention despite identical stability scores. These results are consistent with the roles of TRIC and RGG in improving object--scene compatibility (Section~\ref{sec:supp_reciprocal}).

\section{Camera Adaptation for Object Generation}
\label{sec:supp_camera}

\noindent\textbf{Homography Rectification.}
Pixal3D$^{\dagger}$ (Crop-K) transforms the source intrinsics into the object crop, preserving the original projection. For off-axis objects, however, the transformed principal point generally departs from Pixal3D's native centered camera convention~\cite{li2026pixal3d}. Following the virtual-camera construction of~\cite{yu2021pcls}, H-Rect rotates the camera toward the object at a fixed optical center and warps the appearance crop with the corresponding centered intrinsics. This maintains pixel-to-ray correspondence while matching the generator's camera convention. Adaptive framing further adjusts the crop and virtual intrinsics jointly to accommodate the observed 3D extent within the generation volume.

\noindent\textbf{Complementary Effects.}
The camera ablation isolates these adaptations on 80 3D-FRONT scenes, with TRIC and RGG disabled and before final postprocessing. H-Rect improves source-view IoU from 88.57\% to 95.70\%. Figure~\ref{fig:homography_rectification_qualitative} shows that rectification improves not only silhouette alignment but also generated shape, particularly on SPIn-NeRF~\#12. Adaptive framing alone increases GT-ICP CD from 6.77 to 7.13\,cm, whereas with rectification it reduces CD from 6.50 to 5.76\,cm while retaining 95.73\% source-view IoU. These results indicate that accommodating the guiding 3D extent is most effective when the appearance and generation cameras are consistent with the generator's native convention.

\section{Reconstruction Settings}
\label{sec:supp_configuration}

\noindent\textbf{TRIC and Layer Alignment.}
We apply cyclic routing to all eligible patches in all 24 frozen encoder blocks, allowing identity permutations.
Removal masks are dilated by five pixels to determine patch eligibility across layer transitions.
We express all predictions on common camera rays while preserving their radial distances.
Using common valid background pixels, we estimate per-layer scales via maximum consensus on log-depth ratios with a tolerance of $0.03$.
A shared scalar further aligns the background-aligned source layer with the independent source-image prediction.

\noindent\textbf{Object-to-Scene Guidance.}
For each object, we retain correspondences with valid positive depths in both the layer prediction and the rendered object prior.
Their union across objects defines $S_i$.
For the loss support $\Omega_j$, we apply a one-pixel erosion to mitigate boundary artifacts, retaining the original support if fewer than eight pixels remain.
We sample up to 4096 adjacent pixel pairs and construct long-range pairs through a random permutation cycle over up to 4096 support pixels per object.

Let $D_i^{(0)}$ denote the initializer depth, $V_i$ its valid pixels, and $C_i=V_i\setminus S_i$.
For $e_\Delta(p)=\log\widehat D_\Delta(p)-\log D_i^{(0)}(p)$, the anchoring terms in Eq.~\ref{eq:feature_objective} are
\begin{align}
 \mathcal L_{\mathrm{obj}}
 &=\frac{1}{|\mathcal J_i|}\sum_{j\in\mathcal J_i}
 \left(\frac{1}{|\Omega_j|}\sum_{p\in\Omega_j}e_\Delta(p)\right)^2,\\
 \mathcal L_{\mathrm{ctx}}
 &=\frac{1}{|C_i|}\sum_{p\in C_i}e_\Delta(p)^2.
\end{align}
We set $\mathcal L_{\mathrm{ctx}}=0$ if $C_i$ is empty.
We use $\lambda_{\mathrm{obj}}=\lambda_{\mathrm{ctx}}=10$, $\lambda_f=0.1$, and unit weight for the relative-depth loss with smooth-$L_1$ parameter $\beta=0.02$.
Each of the ten SSR updates performs up to three Adam updates with a learning rate of $0.02$ and a normalized feature perturbation bound of $\operatorname{RMS}(\Delta)\leq0.05$.
We reset the perturbation and optimizer at each SSR step and retain the lowest-objective candidate whose relative-depth loss does not exceed that of the unperturbed proposal.
After refinement, we align the result to the inherited context via median log-depth scaling over common valid ground pixels outside the dilated removal mask, preserving inherited coordinates and validity outside $S_i$.

\noindent\textbf{Scene-to-Object Guidance.}
Sparse-structure sampling starts at $\tau=0.91$.
Surface and exclusion anchoring use strength $0.18$, with output-time cutoffs of $0.65$ and $0.15$, respectively.
We perform ten additional re-noising and denoising cycles per interval with output time at least $0.15$.
Observed points mark their containing latent cells without dilation.
Context depth is obtained from the nearest valid depth of the clean background and previously generated objects.
A cell is excluded only if its nearest camera-space depth exceeds the maximum valid context depth over its entire projected footprint, with complete context coverage required.
Exclusion takes precedence over surface anchoring, and the empty target is obtained by encoding an all-zero occupancy grid.

\noindent\textbf{Ablation Configurations.}
Exclusion guidance is retained across all configurations.
Independent and TRIC only start from noise at $\tau=1$ without surface anchoring.
RGG only retains reciprocal guidance without TRIC, while One-way + TRIC uses unrefined point maps for scene-to-object guidance.
Independent uses source-image FoV, whereas the remaining configurations use their respective background-estimated FoVs.

\section{Limitation of Image Layering}
\label{sec:supp_limitations}
Figure~\ref{fig:supp_layering} illustrates a limitation inherited from 2D image completion. In the SPIn-NeRF example~\cite{mirzaei2023spinnerf}, the completed background foliage overlaps a region of the bench visible in the input, introducing an occlusion inconsistency after assembly. TRIC aligns persistent content across layers, while RGG constrains object geometry using the reconstructed context. Neither explicitly verifies that newly completed background content is compatible with the 3D occupancy of removed objects. Consequently, consistent geometry across shared surfaces does not guarantee correct geometry in newly revealed regions. This motivates incorporating 3D occupancy constraints into image-layer completion.

\end{document}